\documentclass[10pt,twocolumn,letterpaper]{article}

\usepackage[pagenumbers]{cvpr} 

\usepackage{etoolbox}
\patchcmd{\abstract}{\vspace*{12pt}}{\vspace*{4pt}}{}{}
\patchcmd{\endabstract}{\vspace*{12pt}}{\par\vspace{12pt}}{}{}

\usepackage{xcolor}
\usepackage{soul}

\def\clap#1{\hbox to 0pt{\hss#1\hss}}
\def\initials#1{%
  \protect\clap{\smash{\raisebox{1.4ex}{%
    \tiny\textsf{\textit{~~#1}}}}}}

\makeatletter
\newcommand{\NOTE}[3]{%
  \protect\@ifundefined{hidecomments}{%
    \strut{\color{#2}\initials{#1}%
    \protect{{\small$\lfloor$}#3{\small]}}}%
  }{}%
}
\makeatother

\newcommand{\myparagraph}[1]{\noindent\textbf{#1}\:}

\usepackage{booktabs,multirow,graphicx}

\definecolor{cvprblue}{rgb}{0.21,0.49,0.74}
\usepackage[pagebackref,breaklinks,colorlinks,allcolors=cvprblue]{hyperref}

\def\confName{}
\def\confYear{}

\definecolor{ZZColor}{RGB}{0, 90, 255}
\definecolor{SSColor}{RGB}{230, 25, 75}
\definecolor{VDColor}{RGB}{0, 150, 80}
\definecolor{MFColor}{RGB}{245, 130, 0}
\definecolor{ZSColor}{RGB}{145, 30, 180}
\definecolor{YHGColor}{RGB}{0, 170, 190}
\definecolor{JFLColor}{RGB}{140, 90, 40}
\definecolor{IGColor}{RGB}{210, 0, 160}

\newcommand{\method}{\textsc{HoliLight}\xspace}

\title{\method: Holistic Lighting Understanding, Estimation, and Editing}

\author{Zitian Zhang$^{1,2}$ \quad
Sam Sartor$^2$ \quad
Valentin Deschaintre$^2$ \quad
Michael Fischer$^2$ \\
Zhixin Shu$^2$ \quad
Yannick Hold-Geoffroy$^2$ \quad
Jean-Fran\c{c}ois Lalonde$^1$ \quad
Iliyan Georgiev$^2$ \\[2mm]
$^1$Université Laval \qquad $^2$Adobe Research
}

\begin{document}

\twocolumn[{%
    \renewcommand\twocolumn[1][]{#1}%
    \maketitle
    \vspace{-5mm}%
    \includegraphics[width=\linewidth]{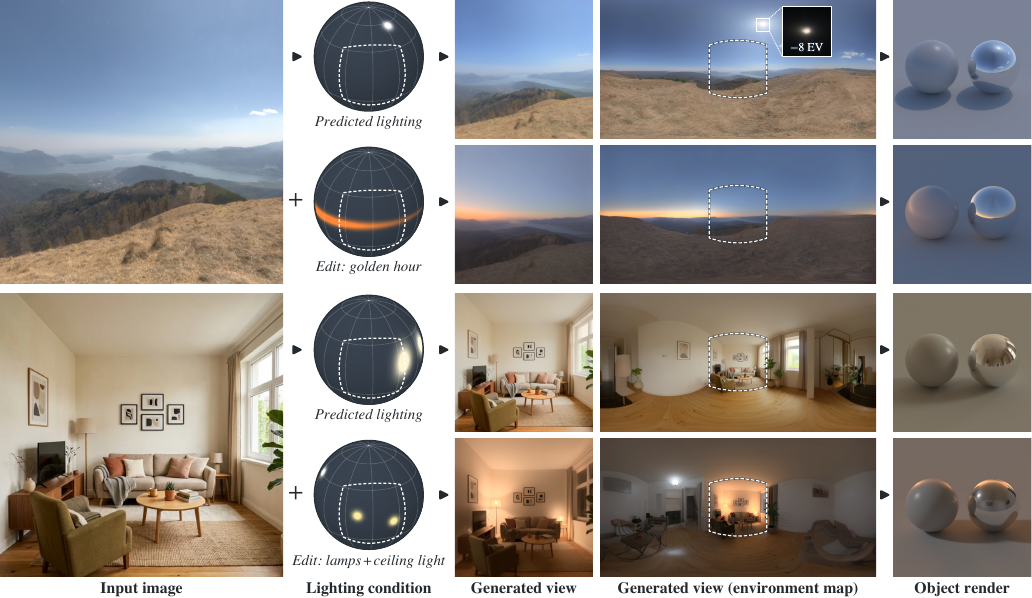}%
    \vspace{-1mm}%
    \captionof{figure}{
        \method unifies light understanding, environment-map estimation and editing. Given a single input image, our understanding model predicts the scene's main light sources as anisotropic spherical Gaussians (ASGs), here visualized on a sphere. Conditioned on the image and predicted/user-edited lighting, our generation model synthesizes an output image at arbitrary field of view (FoV), here showing both input-size and full 360\textdegree{} environment map. The output is high-dynamic-range (HDR) and can be used to illuminate virtual objects.
    }
    \vspace{3mm}
    \label{fig:teaser}
}]

\begin{abstract}
We present a holistic framework for light understanding, environment-map estimation, and image relighting. Traditionally, these three problems have been addressed separately: \emph{light understanding} models predict properties of the individual sources of light within that image (\eg, the sun, lamps, ceiling lights). \emph{Environment-map estimation} models generate a high-dynamic-range (HDR) image of the scene surrounding an input image. And \emph{image relighting} models simulate how the scene would appear under altered light sources (\eg, a turned-off table lamp).
In this work, we argue that the solutions to these problems can complement each other: a good light understanding prior improves environment-map estimation; a good environment-map estimation model improves image relighting; and relighting requires a human-editable lighting representation, provided by a light understanding model.
Our key insight is that by treating regular photos as the center-crops of 360\textdegree{} equirectangular panoramas, we are able to process both images and panoramas in a unified way.
We demonstrate that our holistic light understanding, panorama estimation, and editing framework outperforms specialized state-of-the-art methods in light-estimation accuracy and relighting tasks. 
Additionally, our formulation enables entirely novel capabilities, such as editing off-screen light sources in images or editing environment maps in their native representation.
\\
Project page: \small{\texttt{\url{https://lvsn.github.io/HoliLight}}}.
\end{abstract}

\section{Introduction}

Lighting is a core topic in computer vision and graphics, and it has been studied through several key tasks. 
One such task is \emph{lighting estimation}: recovering a representation of the scene's lighting conditions from an input image. Here, 360\textdegree{} high-dynamic-range (HDR) environment maps \cite{debevec1998rendering} are a popular representation that has received significant attention \cite{Phongthawee2024DiffusionLight, Chinchuthakun2025DiffusionLightTurbo, zhang2026unilight, bolduc2026limo, liang2026luxdit, dastjerdi2023everlight, wang2022stylelight}.
Because a regular camera observes only a fraction of the full 360\textdegree{} field of view (FoV), most lighting estimation methods include a generative component that plausibly fills in the unobserved parts of the scene from visible context cues \cite{Phongthawee2024DiffusionLight}.

We distinguish lighting estimation from the task of \emph{lighting understanding}, which aims to recover incomplete but interpretable representations of the scene lighting. For example, predicting the position of the sun in the sky \cite{hold2017deep, zhang2019all}, the positions of light fixtures within a room \cite{gardner2019deep, li2022physically}, or the overall lighting direction \cite{zhang2026unilight, garon2019fast, li2020inverse}.

Finally, \emph{image relighting} aims to simulate the appearance of an object or scene under \emph{different} lighting than originally captured \cite{griffiths2022outcast,choi2025scribblelight,xing2025luminet,kocsis2024lightit,he2025unirelight,fortier2026spotlight,magar2025lightlab,liang2026luxremix,zhang2026unilight,serranolozano2026synclight}. Because capturing many images of the same scene under varying lighting is difficult at scale, the dominant approach relies on generative models trained on large amounts of synthetic data specifically designed for relighting.

Despite their similarity, these tasks have mostly been studied independently.
Task-specific methods have their own lighting representations, training data, and model architectures, instead of benefiting from a shared underlying understanding of how light interacts with the scene.

We aim to bridge this divide with \method: a holistic, unified solution to light understanding, HDR environment-map estimation, and image relighting. Our \method rests on two key ideas. First, all images live in a \emph{shared spherical coordinate system}. A perspective image and an environment map both observe the sphere of directions surrounding the camera, the image being a crop of the full FoV. The same models can therefore consume and produce images of different FoVs, and a light source behind the camera is expressed in the same frame as one visible in the photo. Second, we describe the scene's light sources \emph{parametrically}, with anisotropic spherical Gaussians (ASGs). Each ASG captures one light through its direction, angular extent, orientation, and HDR color. Unlike an environment map, this description is compact and editable, and acts as an interpretable interface between the two models of \method: a light understanding model that infers ASGs from an input image (\cref{sec:understanding-model}) and a light generation model  that synthesizes detailed HDR appearance conditioned on the input image and these ASGs (\cref{sec:generation-model}).

Together, these two ideas eliminate the distinction between visible and invisible light sources and bridge the gap between lighting-related tasks. Our understanding model can infer the existence of a light source behind the camera, the user can alter its parameters, and our generation model can then produce either a relit image of the same size (field of view) or an entire environment map consistent with the edit.
If the user makes no changes, the synthesized environment map is simply a lighting estimate of the scene around the camera.

We conduct extensive evaluation showing that \method outperforms specialized lighting estimation and relighting methods, while also enabling new capabilities such as editing off-screen light sources and editing environment maps natively in the equirectangular domain.

In summary, our contributions are:
\begin{itemize}
    \item We present the first framework to unify light understanding, estimation, and relighting in a single system.
    \item We eliminate the boundary between visible and off-screen lighting, by jointly processing perspective images and environment maps in a shared coordinate system.
    \item We utilize ASGs as a lighting condition for image and environment map editing, allowing users to edit individual light sources, including those outside the FoV.
    \item We achieve state-of-the-art performance in both HDR environment map generation and relighting.
\end{itemize}

\begin{figure*}[t]
    \centering
    \includegraphics{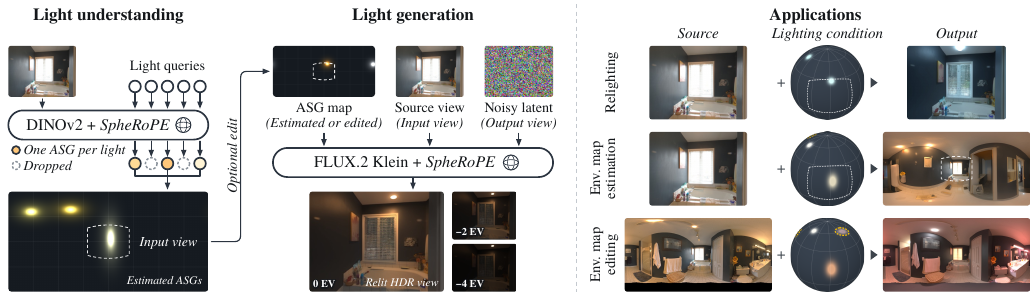}
    \vspace{-3mm}
    \caption{The two models comprising \method. The \textbf{light understanding} model, which predicts ASGs for arbitrary-FoV images (incl. environment maps). The \textbf{light generation model}, given an arbitrary-FoV input image (incl. envmaps), can relight it when given altered ASGs, or estimate the original lighting if given the original Gaussians, and support arbitrary-FoV output. The yellow dashed line indicates light sources on the back.}
    \label{fig:method}
\end{figure*}

\section{Related work}
\myparagraph{Lighting representations and estimation.} 
Lighting has been studied for decades in both graphics and vision, yielding a wide variety of ways to describe illumination. \emph{Parametric} representations aim to describe illumination with a compact set of interpretable parameters. Outdoor lighting in particular is often modeled with physically-based sky models parameterized by sun position and atmospheric conditions \cite{hold2017deep,zhang2019all}, while indoor light sources are commonly approximated by mixtures of spherical Gaussians (SG) \cite{hold2017deep,gardner2019deep,wang2009allfrequency,wang2022stylelight,zhan2021emlight}. Anisotropic SGs (ASGs)~\cite{xu2013anisotropic} allow non-isotropic Gaussians, better fitting most light source shapes present in the wild. 
\emph{Frequency-based} representations instead project lighting onto a spherical basis, such as spherical harmonics (SH) \cite{ramamoorthi2001efficient}, which compactly encode diffuse irradiance and are widely used for lighting estimation \cite{garon2019fast,zhang2026unilight}. Similarly, needlets~\cite{zhan2021sparseneedlets}, a wavelet basis on the sphere, recover higher-frequency effects such as sharp cast shadows using a hierarchical multiscale decomposition. 

In contrast, physically--
based rendering commonly relies on \emph{non-parametric} representations such as environment maps~\cite{debevec1998rendering}, which capture illumination as a spherical image, but are difficult to edit.
Many methods therefore estimate environment maps directly from images~\cite{gardner2017learning,song2019neural,legendre2019deeplight,Phongthawee2024DiffusionLight,liang2026luxdit}, sometimes combining them with parametric lights to retain editability~\cite{weber2022editable,dastjerdi2023everlight}. 
All of the above assume distant illumination; to model spatially varying lighting, prior work predicts lighting at specific 3D locations \cite{garon2019fast,song2019neural}, as dense per-pixel or volumetric fields \cite{li2020inverse,srinivasan20lighthouse,wang2021learning}, or as explicit 3D light sources~\cite{li2022physically}. Spatiotemporal extensions further handle lighting in videos \cite{li2023spatiotemporally,bolduc2026limo}. 

In parallel, a growing body of work learns \emph{implicit} lighting representations, such as the latent spaces of sky and environment map autoencoders~\cite{weber2018learning,hold2019deep}, the latent spaces of generative models~\cite{wang2022stylelight,bhattad2024stylitgan}, or lighting-specific latent spaces learned jointly with scene intrinsics~\cite{zhang2024latent,xing2025luminet}. 

While expressive, each of these representations is learned for a specific task and modality, typically making them mutually incompatible. CLIP~\cite{radford2021clip} democratized the concept of a shared multimodal embedding space, which UniLight~\cite{zhang2026unilight} specialized for lighting by aligning environment maps, irradiance, images, and text. 
Our approach extends this idea to develop a multi-\emph{task} framework that simultaneously performs lighting understanding, estimation, and editing within a unified formulation.

\myparagraph{Relighting.}
Image relighting can be achieved through inverse rendering to first estimate intrinsic scene properties, then re-render them under novel illumination \cite{zeng2024rgbx,zhang2025zerocomp,DiffusionRenderer}.
Other methods instead perform relighting \emph{implicitly} by finetuning large generative models to synthesize relit images directly. The most common choice to drive the lighting conditioning is an HDR environment map, used to relight objects \cite{jin2024neural_gaffer}, portraits \cite{chaturvedi2025synthlight}, scenes \cite{kocsis2024lightit}, and videos \cite{DiffusionRenderer,he2025unirelight}.
In these methods, lighting can be encoded as shading \cite{kocsis2024lightit}, or transferred from a reference image \cite{zhang2024latent,xing2025luminet}.
Lighting can also be implied by context: IC-Light~\cite{zhang2025scaling} relights subjects from a text prompt or a background image, and ZeroComp~\cite{zhang2025zerocomp} composites objects whose shading is inferred from the surrounding scene. UniRelight \cite{he2025unirelight} synthesizes the relit result in a single denoising pass of a diffusion model, while Latent Intrinsics \cite{zhang2024latent} shows that albedo-like intrinsics emerge from training to relight, without any intrinsic supervision.
For a more intuitive user experience, recent work relies on scribbles \cite{choi2025scribblelight}, marks of desired cast shadow positions \cite{fortier2026spotlight}, explicit per-light parameters for visible light sources \cite{magar2025lightlab,serranolozano2026synclight,liang2026luxremix}, or attribute tokens \cite{chaturvedi2025synthlight,chaturvedi2026tokenlight}.

\myparagraph{Toward holistic lighting models.}
While lighting-related work uses task-specific approaches, some methods have recently explored tackling multiple tasks at once. Intrinsic decomposition networks, like RGB$\leftrightarrow$X \cite{zeng2024rgbx} and DiffusionRenderer \cite{DiffusionRenderer}, can perform implicit lighting estimation (through virtual object insertion) and scene relighting. In contrast, we unify lighting understanding, estimation, editing, and relighting tasks in a single joint framework. 

\section{Method}

Our proposed \method method completes lighting tasks with a combination of two transformers, as illustrated in \cref{fig:method}: a light understanding model and a generation model, each producing a distinct output representation.

Our understanding model (\cref{sec:understanding-model}) identifies individual light sources in an image: their direction, shape, size, strength, and color. These per-light parameters are represented as anisotropic spherical Gaussians (ASGs). 
Our generation model (\cref{sec:generation-model}) produces high-dynamic-range images of the scene containing those light sources, which can be either relit photos (same FoV as the input) or $360^\circ$ environment maps representing the entire lighting context.

\subsection{Shared attributes}
\label{sec:shared}

We begin by describing two key attributes shared amongst our understanding and generation models. 

\myparagraph{Anisotropic spherical Gaussians.}
In our framework, each light source corresponds to an anisotropic spherical Gaussian (ASG)~\cite{xu2013anisotropic}. Its central direction locates the light source on the sphere, while its remaining parameters describe its angular extent, orientation, and HDR color. Compared to isotropic SG, ASG can express more complex light shapes, \eg, windows, strip lights, or golden-hour sky; please refer to the supplement for further comparisons.

\myparagraph{Directional positional encoding.} We wish our models to handle input and output images at varying FoVs. One possible solution is to have models always work with 360\textdegree{} equirectangular panoramas and extract crops from them \cite{song2019neural, dastjerdi2023everlight}, but this wastes resolution. Instead, we propose to encode the FoV using SpheRoPE positional embeddings \cite{hirschorn2026spherope}. Instead of computing rotary positional (RoPE) embeddings~\cite{su2024roformer} from 2D image coordinates, SpheRoPE indicates for each image/patch the 3D direction into the surrounding scene, computed from the camera heading (assumed horizontal for the generation model) and field of view. Consequently, images with different projections (\eg, perspective, equirectangular) remain aligned. We also use circular padding~\cite{hilliard2025hdr, stylegan3} for the convolution layers in the VAE decoder of our generative model to further mitigate the seams where environment maps wrap around.

\subsection{Light understanding model}
\label{sec:understanding-model}

We train our understanding model to infer the parameters of the light sources that illuminate the scene in a given image (\cref{fig:method}, left). The model is initialized from the DINOv2-Large~\cite{oquab2023dinov2} vision transformer. We concatenate the input image patches with a set of 16 learnable queries~\cite{li2023blip, pan2025transfer}, $\{\mathbf{z}_i\}_{i=1}^{16}$, and feed them jointly through the attention and feed-forward layers. At the output, each query contains information about a different light source in the image, which an MLP decodes into each light's ASG parameters. 

\myparagraph{Null queries.} Rather than force every scene to contain exactly 16 light sources, we choose 16 as the maximum and allow the model to indicate which queries are populated. Besides the ASG parameters,
we calculate for each query $\mathbf{z}_i$ an ``existence probability'' $p_i$:
\begin{equation}
    p_i = \operatorname{sigmoid}
    \left(
        b - \frac{\mathbf{z}_i^\top\mathbf{n}}{\|\mathbf{z}_i\|_2}
    \right) ,
\label{eq:existence}
\end{equation}
where $\mathbf{n}$ is a learnable ``null'' vector, and $b$ is a learnable bias initialized to zero. An L2-normalized linear head outputs existence logits, analogous to Deformable DETR~\cite{zhu2020deformable}. At inference, a light source is deemed existing if $p_i > 0.5$.

\myparagraph{Hungarian matching.} Since the light sources in a training scene are not presented in any particular sequential order, we use Hungarian matching to find a one-to-one assignment between predicted and ground-truth ASGs, following DETR~\cite{carion2020detr}. The matching cost combines differences in lighting direction, chromaticity, and log-intensity, as well as the existence probability, which favors assigning each ground-truth light to confident tokens.

\myparagraph{Losses.} The light understanding model is trained using a cosine loss on light chromaticity, an L2 loss on log-intensity, and a cosine loss on each ASG direction. For the ASG shape, we represent it with three log-Cholesky parameters, ensuring a positive-definite precision matrix, supervised with an L2 loss. We also include a loss on the Gaussian density over a fine grid of directions (\ie, a loss on the ASG rendering) with resolution $64\!\times\!128$. Finally, we supervise the existence probabilities $p_i$ from \cref{eq:existence} with binary cross-entropy, \ie, matched light sources should have probability 1, unmatched ones probability 0.

\subsection{Light generation model}
\label{sec:generation-model}

Given an observed image and an ASG lighting condition, our generator synthesizes a detailed HDR image containing the ASG-given light sources (\cref{fig:method}, middle). 
We train on a mix of perspective crops and 360\textdegree{} environment maps, to enable image relighting (img$\rightarrow$img), environment estimation (img$\rightarrow$env), and environment editing (env$\rightarrow$env). The FoV, aspect ratio and/or projection are indicated to the model solely via the SpheRoPE encodings (cf. \cref{sec:shared}).

The generation model is initialized from the FLUX.2 Klein 4B~\cite{flux-2-2025} image-editing diffusion transformer and fine-tuned with both a flow-matching diffusion loss~\cite{lipman2023flow} and an end-to-end rendering loss.

\myparagraph{Dynamic range.}
Because transformers (and diffusion models in particular) are more stable when trained on bounded data, we encode all HDR images using a smoothed variant of the PU21 transform~\cite{azimi2021pu21, wu2026x2hdr}, which we empirically determined to perform better than raw PU21 (details in supplement). Across all tasks, the generation model outputs smooth-PU21-encoded HDR, which we recover to linear space. For visualization and metric computation, we encode to LDR using a $\gamma\!=\!2.2$ tone-mapping curve.

\myparagraph{Model inputs.} 
The source image and ASGs are provided as reference images, and we craft a text prompt roughly describing the estimation/relighting task (see supplement). We construct the ASG reference image by rasterizing the ASGs onto an equirectangular panorama with a black background, and translate the ASG's strength and color to bounded RGB pixels via PU21 encoding. The source-image and ASG references are VAE encoded as usual.

\begin{figure}[t]
\centering
\begingroup
\ifdefined\rlfigh\else\newlength{\rlfigh}\fi
\setlength{\rlfigh}{\dimexpr(\linewidth-3pt)*1000/7334\relax}
\setlength{\tabcolsep}{0pt}
\renewcommand{\arraystretch}{0}
\begin{tabular}{@{}c@{\hspace{1pt}}c@{\hspace{1pt}}c@{\hspace{1pt}}c@{}}
\includegraphics[height=\rlfigh]{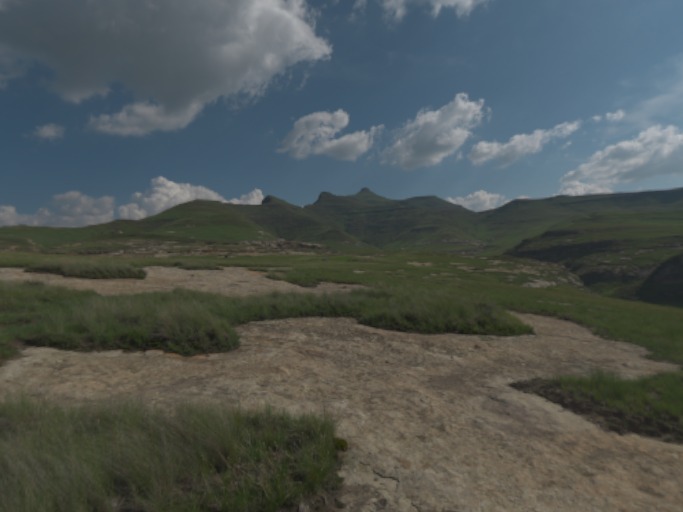} & \includegraphics[height=\rlfigh]{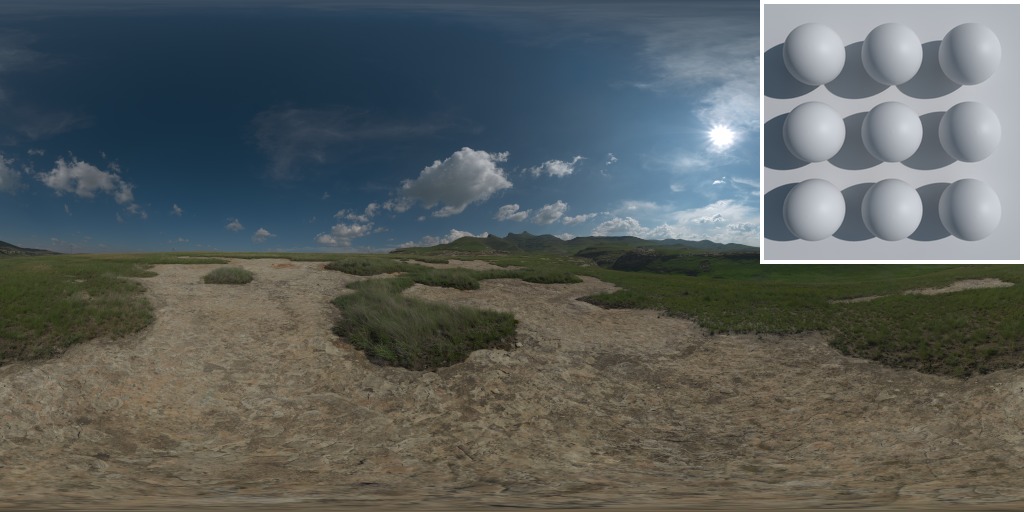} & \includegraphics[height=\rlfigh]{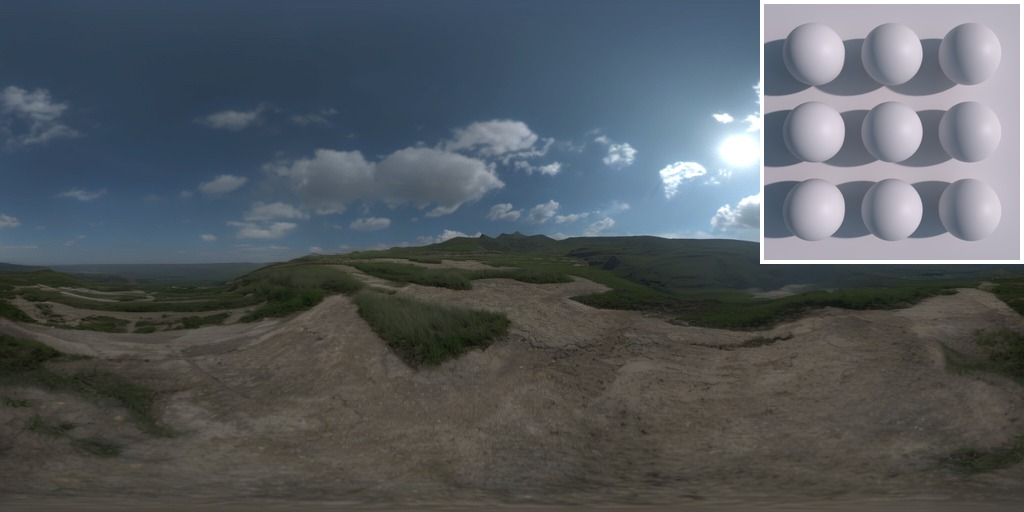} & \includegraphics[height=\rlfigh]{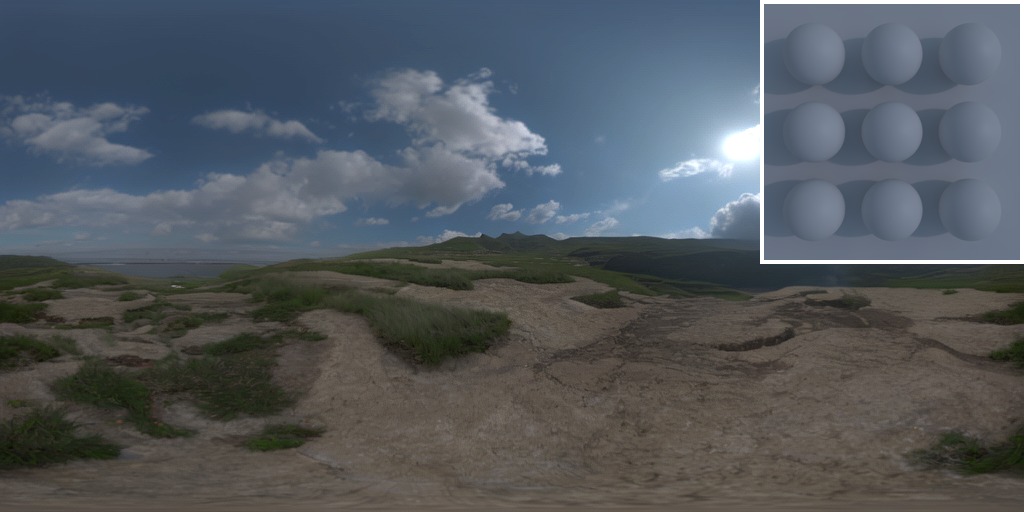} \\[1pt]
\includegraphics[height=\rlfigh]{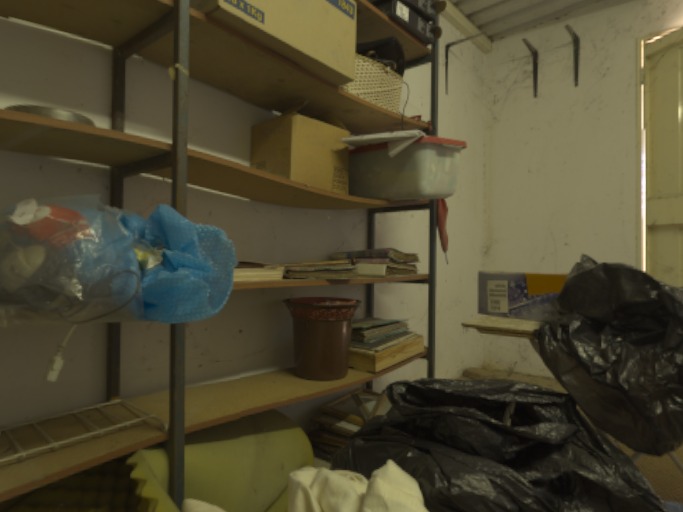} & \includegraphics[height=\rlfigh]{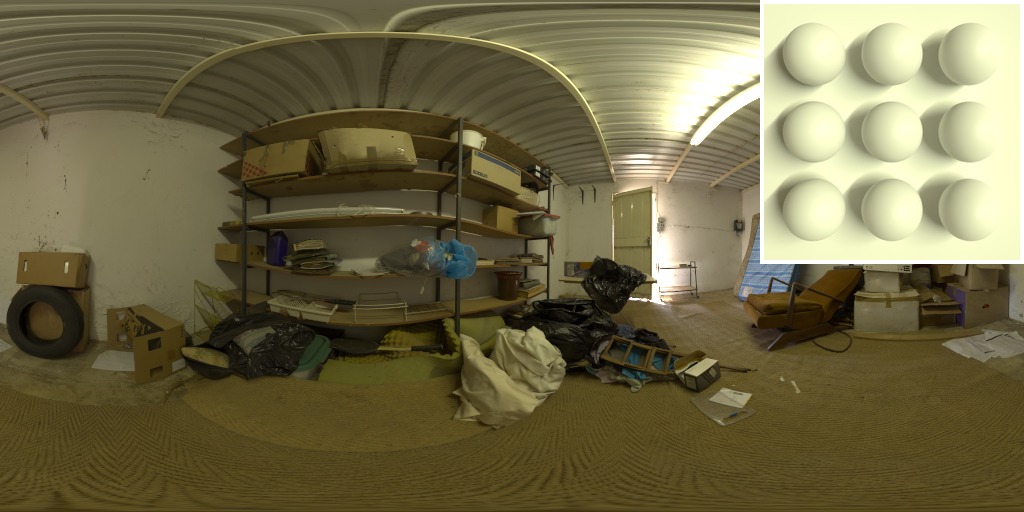} & \includegraphics[height=\rlfigh]{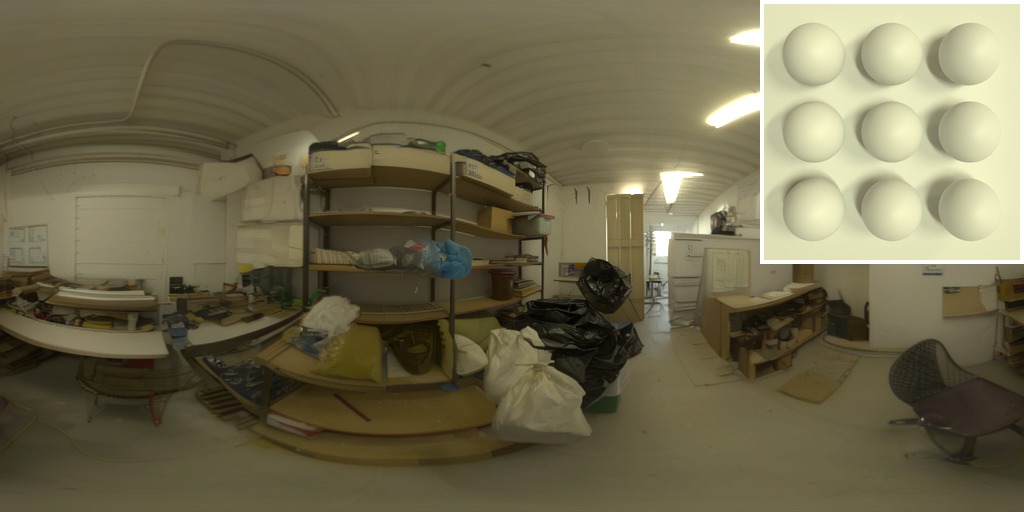} & \includegraphics[height=\rlfigh]{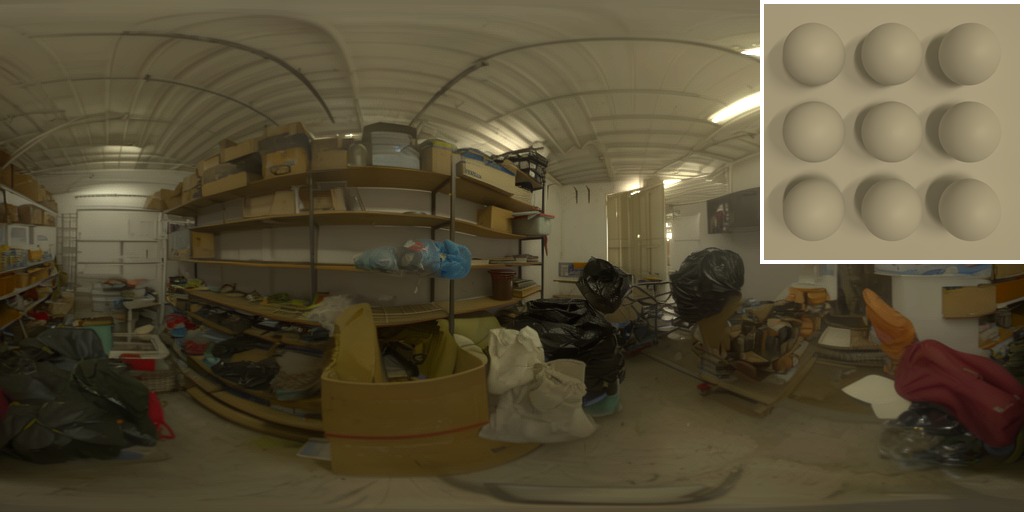} \\[2pt]
\makebox[1.3340\rlfigh]{\scriptsize\strut Input} & \makebox[2.0000\rlfigh]{\scriptsize\strut GT} & \makebox[2.0000\rlfigh]{\scriptsize\strut w/ render loss} & \makebox[2.0000\rlfigh]{\scriptsize\strut w/o render loss} \\
\end{tabular}
\endgroup
\caption{Effect of the render loss on the HDR environment map estimation task. Each environment map shows its nine-sphere diffuse render as a top-right inset.}
\label{fig:render-loss}
\end{figure}

\myparagraph{Rendering loss.} We train the generator with the usual flow-matching loss against ground truths. However, we found the diffusion loss to prioritize fine details and provide poor overall color accuracy and intensity for downstream rendering tasks (see \cref{fig:render-loss}). To address this issue, we additionally employ a rendering loss \cite{zhang2017learning,zhang2019all,zhang2025color}. Every 8 training steps, we run 4-step inference from noise, followed by VAE and PU21 decoding to obtain linear radiance. The resulting environment map (or partial crop thereof) is multiplied by the precomputed light-transport matrix for a fixed scene with 9 diffuse spheres, and we compute an RMSE loss against an equivalent render of the ground-truth environment map. The rendering loss is backpropagated through the decoding and denoising steps to update the model. 

\subsection{Training data}

We train our two models on a mix of real and synthetic data. 

\myparagraph{Synthetic data.} We make use of the synthetic LuxRemix dataset \cite{liang2026luxremix}. For each camera viewpoint within an interior scene, LuxRemix offers up to 7 one-light-at-a-time (OLAT) renders in 360\textdegree{} equirectangular projection, measuring the radiance contribution of each of the scene's light sources in isolation. 
As in LuxRemix, we randomly mix the OLATs in linear space to simulate the appearance of any lights combination. We use such remixes both as input images and ground-truth environment maps. We produce an ASG representation of each randomly remixed scene by fitting the position and shape of a single ASG to each light mask, and by setting its color and intensity from the RGB multiplier of that light's OLAT in the remix (randomly chosen).

Our understanding model uses random LDR crops of the remixed environment maps as training input and the corresponding fitted ASG representations as ground-truth. Our generation model uses one remix as input and a different remix as ground-truth, with the output's ASG representation as conditioning. We found that visible light sources often remain on even when removed from the target lighting. To address this, we increase the probability of sampling a target lit by only a subset of lights from the observation.

\myparagraph{Real data.} 
\label{paragraph: Real training data} 
We collect 5,938 HDR 360\textdegree{} environment maps from Poly Haven \cite{polyhaven2023poly}, Laval Indoor and Outdoor \cite{gardner2017learning, hold2019deep} datasets, and a stock-photo library. We extract 9 crops with a 40\textdegree{} interval azimuthal rotations from each panorama.

Creating an ASG representation from an HDR environment map is difficult, since ASGs should correspond to semantic ``light sources'' rather than arbitrary bright regions. We prompt SAM3~\cite{carion2026sam} with a fixed set of light-source types customized for indoor and outdoor environment maps, and assign an ASG to each resulting segment. We fit the ASG position and shape to the segmented mask, like for LuxRemix. The remaining ASG parameters are optimized by stochastic gradient descent, to minimize the L2 loss in log space between their total per-direction radiance and the source HDR environment map.

The light understanding model can be trained on an LDR crop of the source environment map, together with the optimized ASG representation as pseudo-ground truth. The same data can be used to train the lighting generation model on the estimation task, with the uncropped source environment map as the target.

\begin{table}[t]
\centering
\caption{Lighting prediction evaluation. \emph{Top:} the predicted light-source parameters are compared against pseudo ground-truth ASGs. UniLight (SH) is scored via ASGs fitted to its non-negative 3rd-order SH reconstructions. \emph{Bottom:} the light parameters are extracted from each method's estimated HDR environment map with the same ASG fitting procedure. In each section, best result is in bold, second best is underlined.
}
\label{tab:asg-lighting}
\small
\setlength{\tabcolsep}{2.5pt}
\resizebox{\ifdim\width>\linewidth\linewidth\else\width\fi}{!}{%
\begin{tabular}{@{}lccccc@{}}
\toprule
\textbf{Method} & \textbf{Recall}@30$_\uparrow$ & \textbf{Dir.} (\textdegree)$_\downarrow$ & \textbf{Log-I}$_\downarrow$ & \textbf{Color} (\textdegree)$_\downarrow$ & \textbf{Shape IoU}$_\uparrow$ \\
\midrule
\multicolumn{6}{l}{\textit{Light understanding model (parametric lighting)}} \\
UniLight (SH)~\cite{zhang2026unilight} & \underline{0.187} & 49.557 & \underline{3.082} & \underline{11.211} & 0.147 \\
EverLight (SG)~\cite{dastjerdi2023everlight} & 0.172 & \underline{48.012} & 4.806 & 16.931 & \underline{0.283} \\
\textbf{\method (ours, ASG)} & \textbf{0.462} & \textbf{25.534} & \textbf{1.707} & \textbf{10.970} & \textbf{0.613} \\
\cmidrule{1-6}
\multicolumn{6}{l}{\textit{Light generation model (ASG fitted to generated env. map)}} \\
EverLight~\cite{dastjerdi2023everlight} & 0.447 & 45.245 & 5.697 & 18.812 & 0.344 \\
LuxDiT~\cite{liang2026luxdit} & 0.522 & \underline{32.515} & \underline{2.854} & \underline{14.019} & \underline{0.459} \\
DiffusionLight-Turbo~\cite{Chinchuthakun2025DiffusionLightTurbo} & 0.477 & 42.291 & 4.429 & 16.034 & 0.325 \\
UniLight~\cite{zhang2026unilight} & 0.469 & 41.447 & 5.152 & 15.510 & 0.451 \\
LiMo~\cite{bolduc2026limo} & \underline{0.534} & 38.411 & 4.158 & 14.397 & 0.359 \\
\textbf{\method (ours)} & \textbf{0.577} & \textbf{30.883} & \textbf{2.467} & \textbf{11.851} & \textbf{0.617} \\
\bottomrule
\end{tabular}%
}
\end{table}

\begin{table*}[t]
\centering
\caption{Quantitative evaluation of environment-map estimation. We evaluate the estimated maps directly (left) and via renders of a synthetic scene comprising nine diffuse spheres on a plane (right; see \cref{fig:lighting-images} for illustration). Best result is in bold, second best is underlined. $^\ddagger$StyleLight~\cite{wang2022stylelight} supports only indoor scenes. $^\dagger$The Poly Haven test set partially includes samples used to train LiMo~\cite{bolduc2026limo}.}
\label{tab:lighting-metrics}
\small
\setlength{\tabcolsep}{2.5pt}
\resizebox{\ifdim\width>\linewidth\linewidth\else\width\fi}{!}{%
\begin{tabular}{@{}clcccccc@{\hspace{10pt}}cccccc@{}}
\toprule
\multirow{2}{*}{\textbf{Dataset}} & \multicolumn{1}{c}{\multirow{2}{*}{\textbf{Method}}} & \multicolumn{6}{c}{\textbf{Environment map}} & \multicolumn{6}{c}{\textbf{Nine diffuse spheres}} \\
\cmidrule(lr){3-8} \cmidrule(lr){9-14}
 & & \textbf{PSNR}$_\uparrow$ & \textbf{SSIM}$_\uparrow$ & \textbf{LPIPS}$_\downarrow$ & \textbf{DreamSim}$_\downarrow$ & \textbf{CVVDP}$_\uparrow$ & \textbf{Ang.}$_\downarrow$ & \textbf{PSNR}$_\uparrow$ & \textbf{SSIM}$_\uparrow$ & \textbf{LPIPS}$_\downarrow$ & \textbf{DreamSim}$_\downarrow$ & \textbf{CVVDP}$_\uparrow$ & \textbf{Ang.}$_\downarrow$ \\
\midrule
\multirow{7}{*}{\rotatebox[origin=c]{90}{\footnotesize Laval Indoor}} & StyleLight~\cite{wang2022stylelight} & 7.47 & 0.456 & 0.633 & 0.401 & 5.585 & \underline{10.788} & 10.94 & 0.800 & 0.319 & 0.227 & 7.841 & 6.681 \\
 & EverLight~\cite{dastjerdi2023everlight} & 13.56 & 0.486 & \underline{0.600} & \underline{0.326} & 5.650 & 12.213 & 14.63 & 0.765 & 0.249 & 0.211 & 7.759 & 7.649 \\
 & LuxDiT~\cite{liang2026luxdit} & 8.83 & 0.471 & 0.673 & 0.397 & 5.614 & 11.318 & 11.25 & 0.794 & 0.354 & 0.240 & 7.662 & 6.577 \\
 & DiffusionLight-Turbo~\cite{Chinchuthakun2025DiffusionLightTurbo} & 12.57 & 0.513 & 0.615 & 0.449 & 5.539 & 12.100 & 15.01 & 0.806 & 0.287 & 0.205 & 7.692 & 8.254 \\
 & UniLight~\cite{zhang2026unilight} & 13.85 & 0.515 & 0.615 & 0.348 & 5.629 & 12.890 & 17.45 & \underline{0.883} & \underline{0.238} & 0.171 & \textbf{8.167} & 6.792 \\
 & LiMo~\cite{bolduc2026limo} & \underline{14.10} & \underline{0.561} & 0.621 & 0.385 & \underline{5.717} & 11.463 & \underline{17.73} & 0.872 & \textbf{0.218} & \underline{0.160} & 7.982 & \underline{4.813} \\
\cmidrule{2-14}
 & \textbf{\method (ours)} & \textbf{14.82} & \textbf{0.575} & \textbf{0.542} & \textbf{0.208} & \textbf{5.920} & \textbf{9.832} & \textbf{19.78} & \textbf{0.910} & \textbf{0.218} & \textbf{0.141} & \underline{8.059} & \textbf{4.708} \\
\midrule
\multirow{7}{*}{\rotatebox[origin=c]{90}{\footnotesize Poly Haven Indoor}} & StyleLight$^\ddagger$ \cite{wang2022stylelight} & 7.68 & 0.316 & 0.708 & 0.448 & 5.002 & 14.602 & 12.26 & \underline{0.818} & 0.372 & 0.254 & 7.008 & 9.125 \\
 & EverLight~\cite{dastjerdi2023everlight} & 12.38 & 0.466 & \underline{0.604} & \underline{0.329} & 5.528 & 9.945 & 12.03 & 0.694 & 0.322 & 0.259 & 7.011 & 9.394 \\
 & LuxDiT~\cite{liang2026luxdit} & 9.17 & 0.512 & 0.661 & 0.332 & \textbf{6.118} & \underline{8.385} & 11.98 & 0.803 & 0.360 & 0.228 & 7.579 & 6.372 \\
 & DiffusionLight-Turbo~\cite{Chinchuthakun2025DiffusionLightTurbo} & 11.62 & 0.539 & 0.628 & 0.441 & 5.576 & 9.910 & 13.50 & 0.773 & 0.306 & 0.217 & 7.051 & 7.428 \\
 & UniLight~\cite{zhang2026unilight} & 12.33 & 0.505 & 0.644 & 0.404 & 5.591 & 13.357 & 14.19 & 0.812 & 0.305 & 0.210 & \textbf{7.663} & 8.498 \\
 & LiMo$^\dagger$ \cite{bolduc2026limo} & \underline{13.12} & \underline{0.585} & 0.623 & 0.379 & 5.745 & 8.663 & \underline{14.90} & 0.807 & \underline{0.274} & \underline{0.185} & 7.520 & \textbf{5.740} \\
\cmidrule{2-14}
 & \textbf{\method (ours)} & \textbf{14.01} & \textbf{0.608} & \textbf{0.527} & \textbf{0.224} & \underline{6.078} & \textbf{7.537} & \textbf{17.26} & \textbf{0.872} & \textbf{0.267} & \textbf{0.181} & \underline{7.640} & \underline{6.286} \\
\midrule
\multirow{6}{*}{\rotatebox[origin=c]{90}{\footnotesize Poly Haven Outdoor}} & EverLight~\cite{dastjerdi2023everlight} & 14.64 & 0.547 & \underline{0.555} & \underline{0.286} & 6.777 & 9.044 & 14.91 & 0.836 & 0.287 & 0.233 & 7.192 & 11.244 \\
 & LuxDiT~\cite{liang2026luxdit} & 10.99 & 0.527 & 0.628 & \underline{0.286} & \textbf{7.231} & \textbf{6.952} & 12.58 & 0.851 & 0.366 & 0.282 & 7.983 & 8.396 \\
 & DiffusionLight-Turbo~\cite{Chinchuthakun2025DiffusionLightTurbo} & 13.20 & 0.568 & 0.617 & 0.423 & 6.485 & 9.001 & 15.68 & 0.864 & 0.271 & 0.207 & 7.036 & 8.031 \\
 & UniLight~\cite{zhang2026unilight} & 15.21 & 0.545 & 0.568 & 0.406 & 6.816 & 11.721 & 15.86 & 0.877 & 0.253 & 0.169 & 7.968 & 7.795 \\
 & LiMo$^\dagger$ \cite{bolduc2026limo} & \underline{15.95} & \underline{0.593} & 0.622 & 0.358 & 6.861 & 7.745 & \underline{17.71} & \underline{0.894} & \textbf{0.219} & \underline{0.145} & \underline{8.081} & \textbf{5.010} \\
\cmidrule{2-14}
 & \textbf{\method (ours)} & \textbf{16.31} & \textbf{0.596} & \textbf{0.486} & \textbf{0.201} & \underline{7.109} & \underline{7.409} & \textbf{18.27} & \textbf{0.905} & \underline{0.221} & \textbf{0.137} & \textbf{8.102} & \underline{6.160} \\
\bottomrule
\end{tabular}%
}
\end{table*}

\section{Experiments}

\subsection{Experimental methodology}

\myparagraph{Lighting benchmarks.} We evaluate our approach on two standard benchmarks: the Laval Indoor HDR~\cite{gardner2017learning} test split (289 scenes) and the Poly Haven~\cite{polyhaven2023poly} dataset excluding our training samples, split into indoor (130 scenes) and outdoor (493 scenes), following previous methods \cite{Phongthawee2024DiffusionLight, Chinchuthakun2025DiffusionLightTurbo, bolduc2026limo}. From each panorama, we take 10 crops with 36\textdegree{} azimuthal rotation intervals, each with a vertical FoV of 60\textdegree{} at 4:3 aspect ratio. All environment maps have $512\!\times\!1024$ resolution.

\myparagraph{Relighting benchmark.} 
\label{paragraph:relighting benchmark} 
To our knowledge, no existing datasets provide ground-truth relighting with both in-frame and out-of-frame light sources. We generate a set of 40 synthetic Blender~\cite{blender} scenes with GPT-6 Astra, given interior photos as condition, and render the OLAT crops at $60$\textdegree{} FoV and their corresponding HDR environment maps, with respective resolutions $512\!\times\!512$ and $512\!\times\!1024$.

\myparagraph{Metrics.} We evaluate environment maps both directly and via renders of 9 diffuse spheres on a ground plane lit by these maps \cite{weber2022editable}. We report PSNR, SSIM \cite{wang2004ssim}, LPIPS \cite{zhang2018lpips}, and DreamSim \cite{fu2023dreamsim} metrics on clipped and tone-mapped ($\gamma\!=\!2.2$) images. We also use ColorVideoVDP (CVVDP) \cite{mantiuk2024colorvideovdp} and chromaticity angular error (Ang.) on the linear HDR images to measure dynamic-range and color accuracy. 

\begin{figure}[t]
\centering
\begingroup
\setlength{\tabcolsep}{1pt}
\renewcommand{\arraystretch}{0}
\begin{tabular}{@{}cccccc@{}}
\multicolumn{1}{c}{\scriptsize Input} & \multicolumn{1}{c}{\scriptsize DL-Turbo~\cite{Chinchuthakun2025DiffusionLightTurbo}} & \multicolumn{1}{c}{\scriptsize UniLight~\cite{zhang2026unilight}} & \multicolumn{1}{c}{\scriptsize LiMo~\cite{bolduc2026limo}} & \multicolumn{1}{c}{\scriptsize \textbf{Ours}} & \multicolumn{1}{c}{\scriptsize GT} \\
\addlinespace[2pt]
\parbox[c]{\dimexpr(\linewidth-10\tabcolsep)/6\relax}{\includegraphics[width=\linewidth]{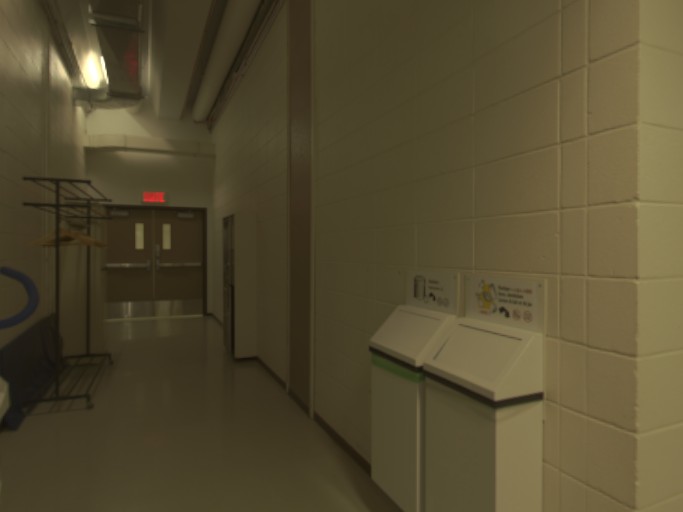}} & \parbox[c]{\dimexpr(\linewidth-10\tabcolsep)/6\relax}{\begin{tabular}[c]{@{}c@{}}\includegraphics[width=\linewidth]{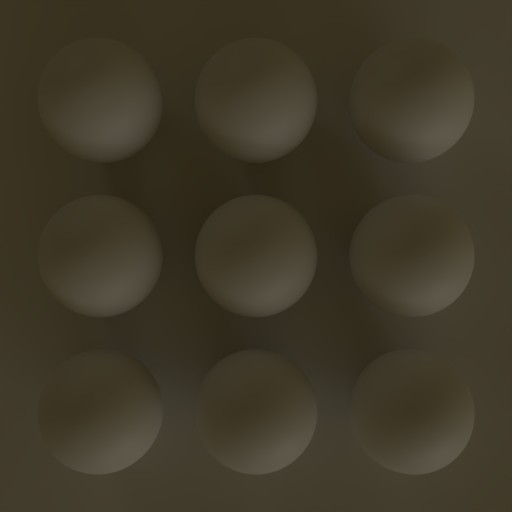}\\[1pt]\includegraphics[width=\linewidth]{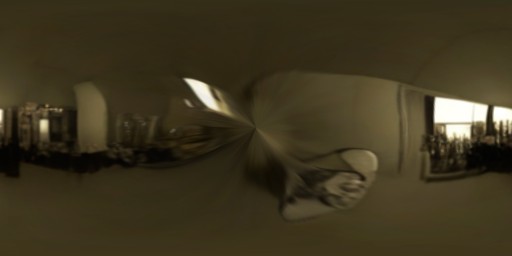}\end{tabular}} & \parbox[c]{\dimexpr(\linewidth-10\tabcolsep)/6\relax}{\begin{tabular}[c]{@{}c@{}}\includegraphics[width=\linewidth]{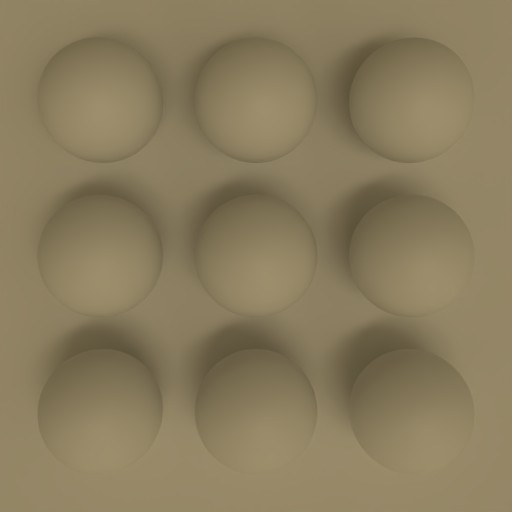}\\[1pt]\includegraphics[width=\linewidth]{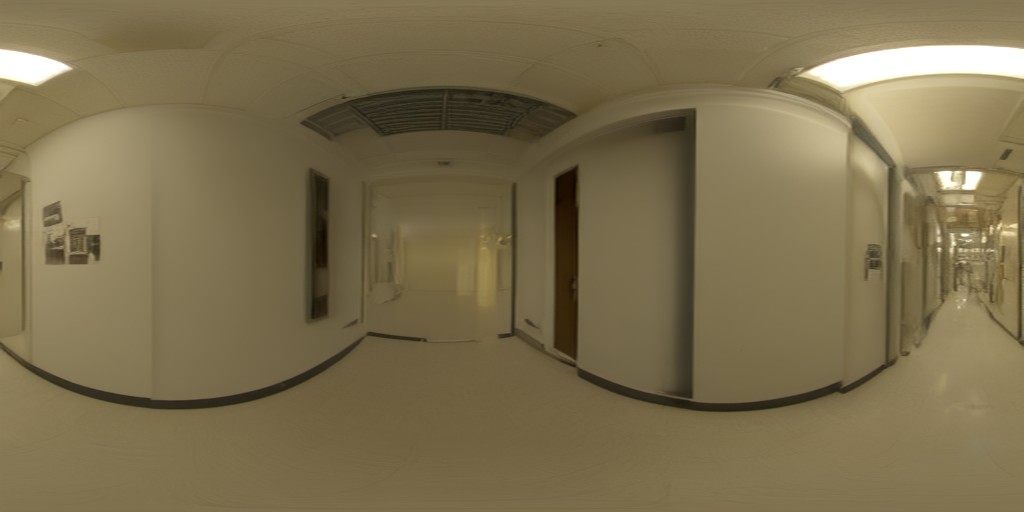}\end{tabular}} & \parbox[c]{\dimexpr(\linewidth-10\tabcolsep)/6\relax}{\begin{tabular}[c]{@{}c@{}}\includegraphics[width=\linewidth]{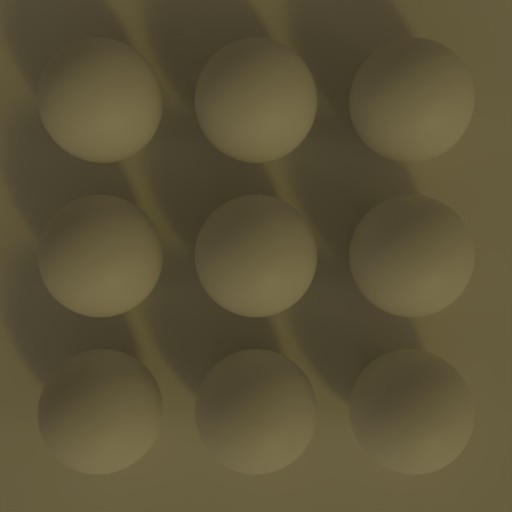}\\[1pt]\includegraphics[width=\linewidth]{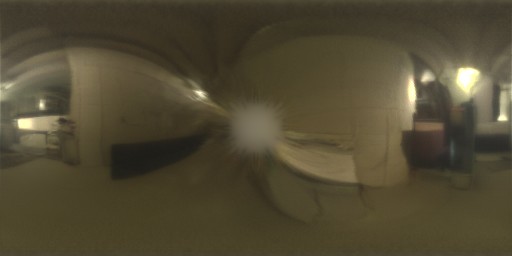}\end{tabular}} & \parbox[c]{\dimexpr(\linewidth-10\tabcolsep)/6\relax}{\begin{tabular}[c]{@{}c@{}}\includegraphics[width=\linewidth]{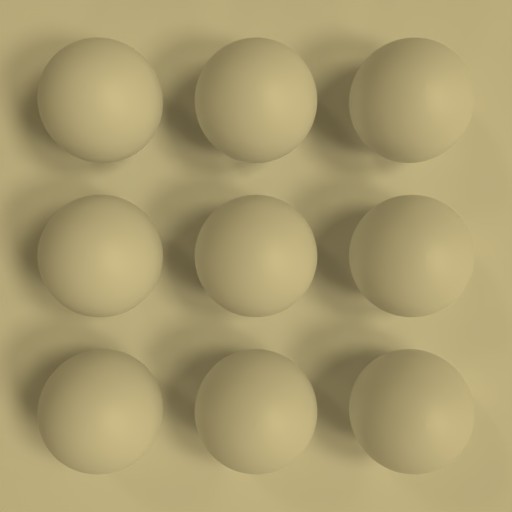}\\[1pt]\includegraphics[width=\linewidth]{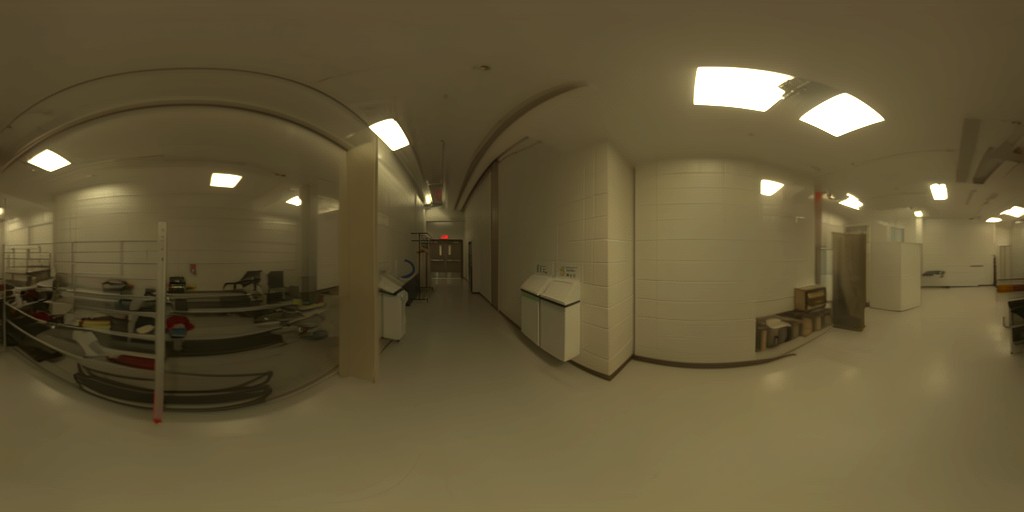}\end{tabular}} & \parbox[c]{\dimexpr(\linewidth-10\tabcolsep)/6\relax}{\begin{tabular}[c]{@{}c@{}}\includegraphics[width=\linewidth]{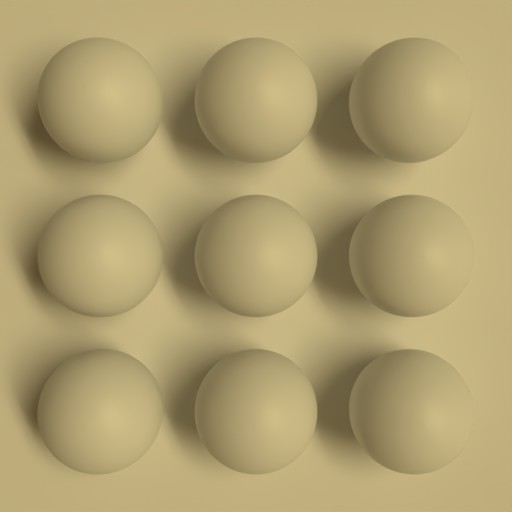}\\[1pt]\includegraphics[width=\linewidth]{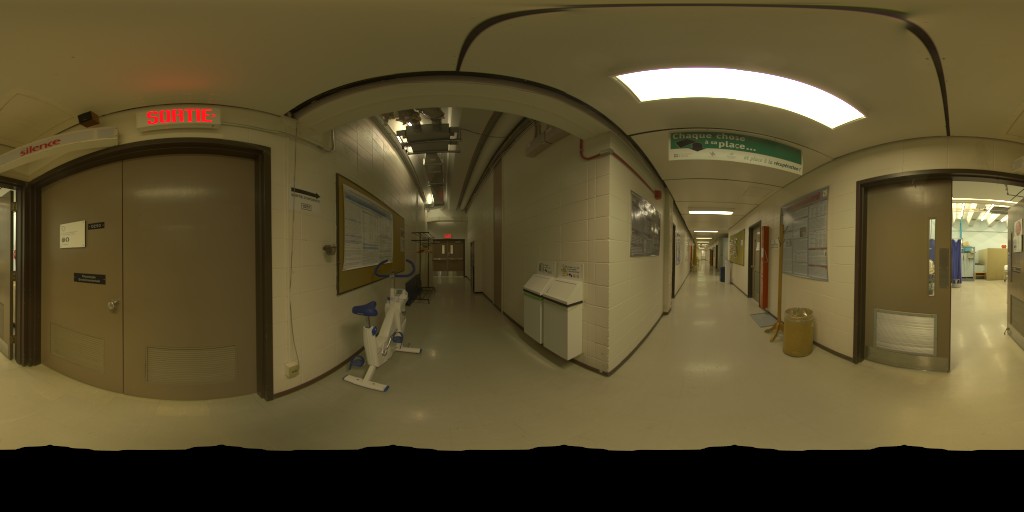}\end{tabular}} \\
\addlinespace[3pt]
\parbox[c]{\dimexpr(\linewidth-10\tabcolsep)/6\relax}{\includegraphics[width=\linewidth]{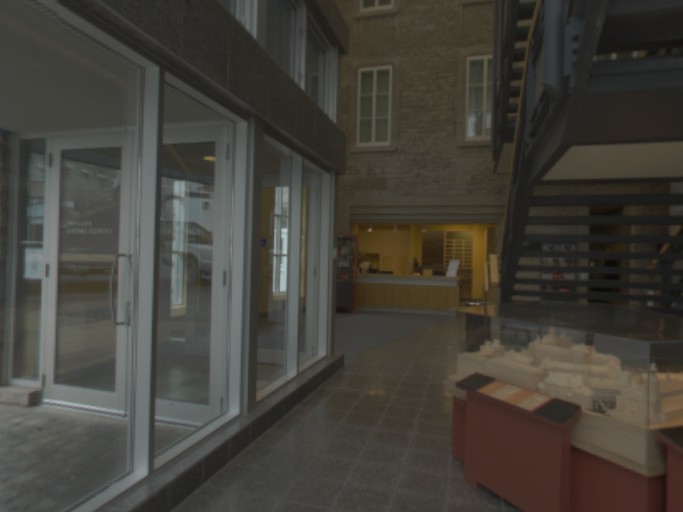}} & \parbox[c]{\dimexpr(\linewidth-10\tabcolsep)/6\relax}{\begin{tabular}[c]{@{}c@{}}\includegraphics[width=\linewidth]{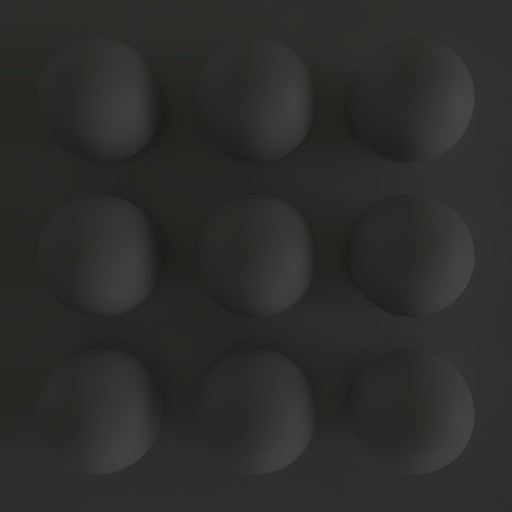}\\[1pt]\includegraphics[width=\linewidth]{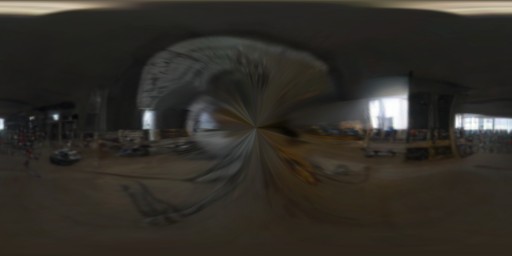}\end{tabular}} & \parbox[c]{\dimexpr(\linewidth-10\tabcolsep)/6\relax}{\begin{tabular}[c]{@{}c@{}}\includegraphics[width=\linewidth]{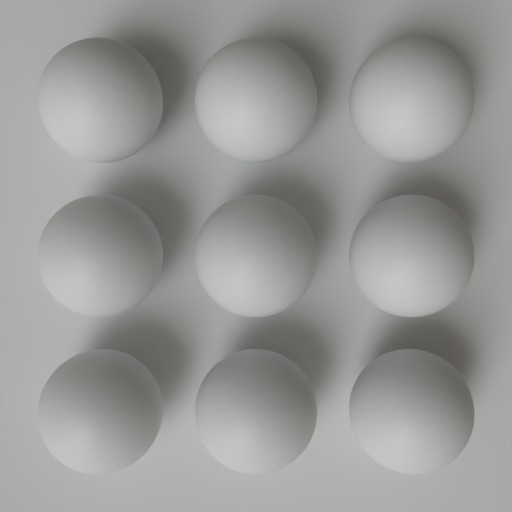}\\[1pt]\includegraphics[width=\linewidth]{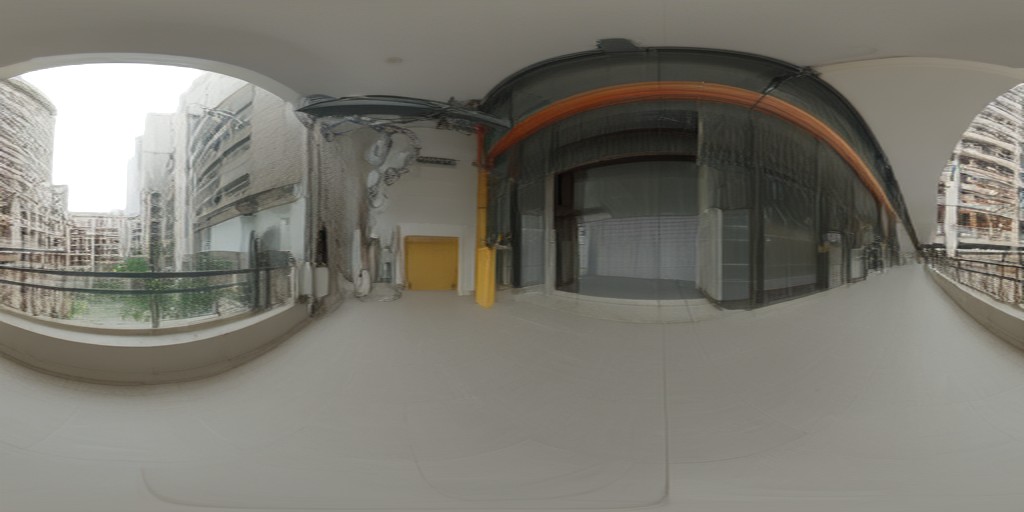}\end{tabular}} & \parbox[c]{\dimexpr(\linewidth-10\tabcolsep)/6\relax}{\begin{tabular}[c]{@{}c@{}}\includegraphics[width=\linewidth]{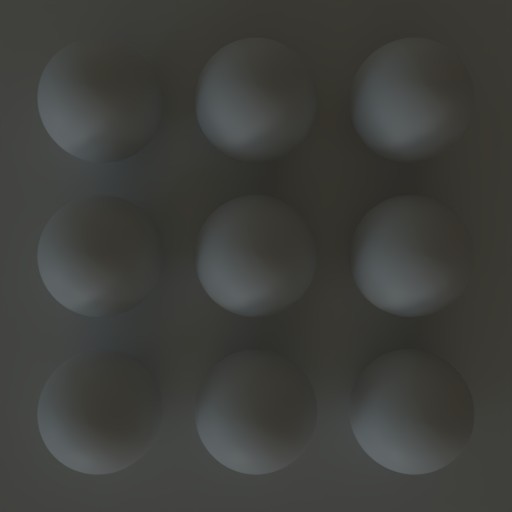}\\[1pt]\includegraphics[width=\linewidth]{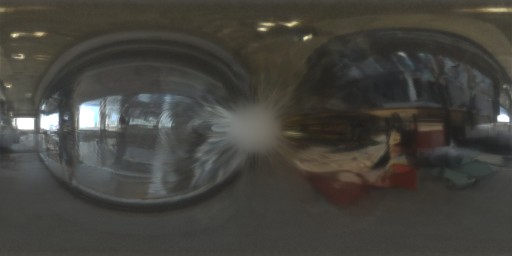}\end{tabular}} & \parbox[c]{\dimexpr(\linewidth-10\tabcolsep)/6\relax}{\begin{tabular}[c]{@{}c@{}}\includegraphics[width=\linewidth]{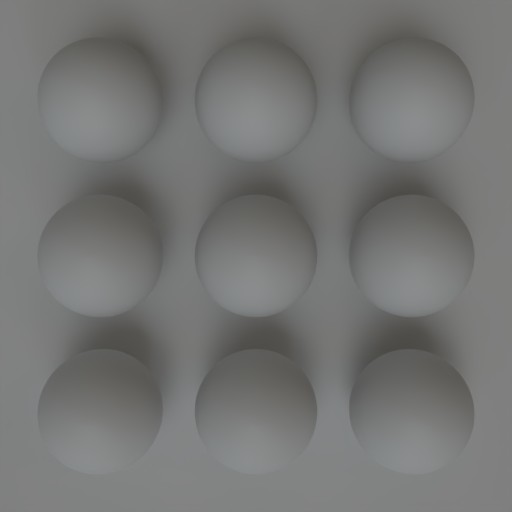}\\[1pt]\includegraphics[width=\linewidth]{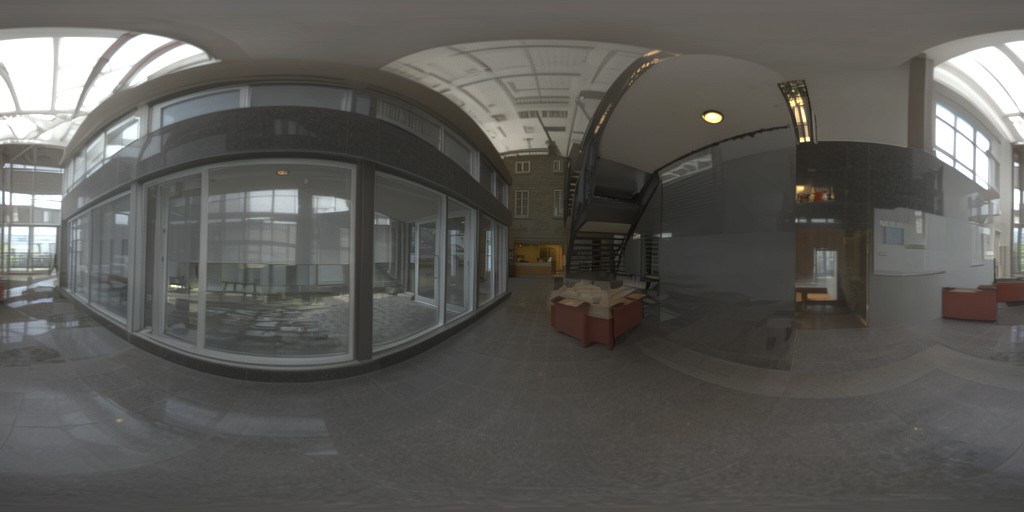}\end{tabular}} & \parbox[c]{\dimexpr(\linewidth-10\tabcolsep)/6\relax}{\begin{tabular}[c]{@{}c@{}}\includegraphics[width=\linewidth]{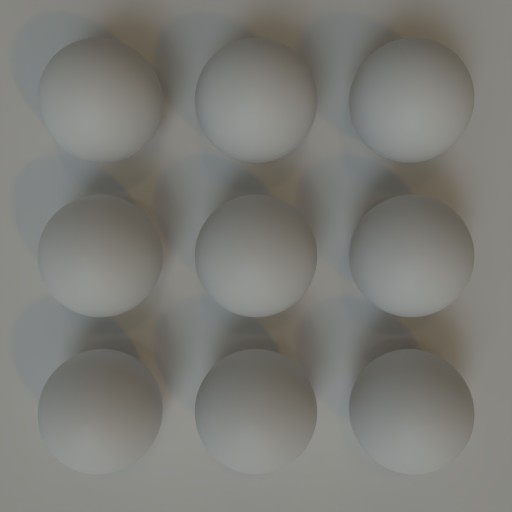}\\[1pt]\includegraphics[width=\linewidth]{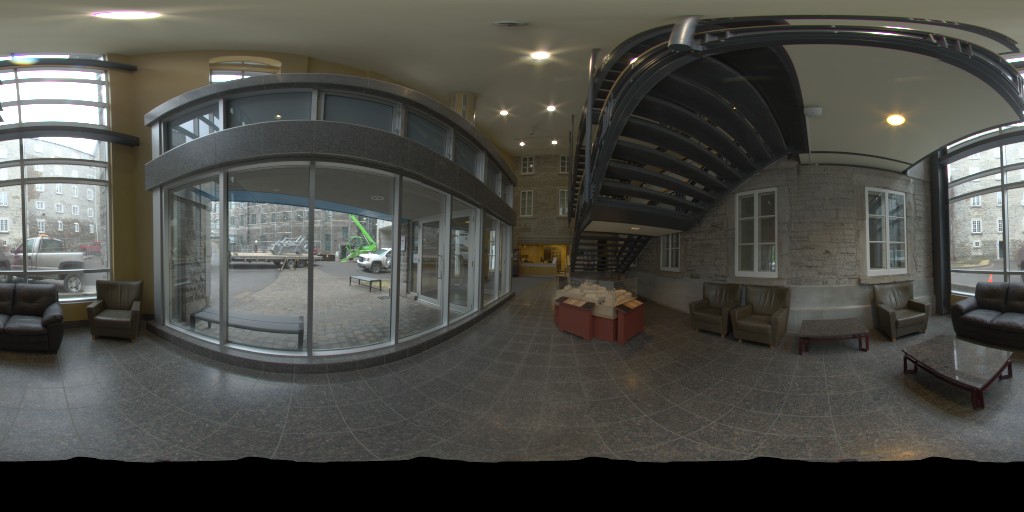}\end{tabular}} \\
\addlinespace[3pt]
\parbox[c]{\dimexpr(\linewidth-10\tabcolsep)/6\relax}{\includegraphics[width=\linewidth]{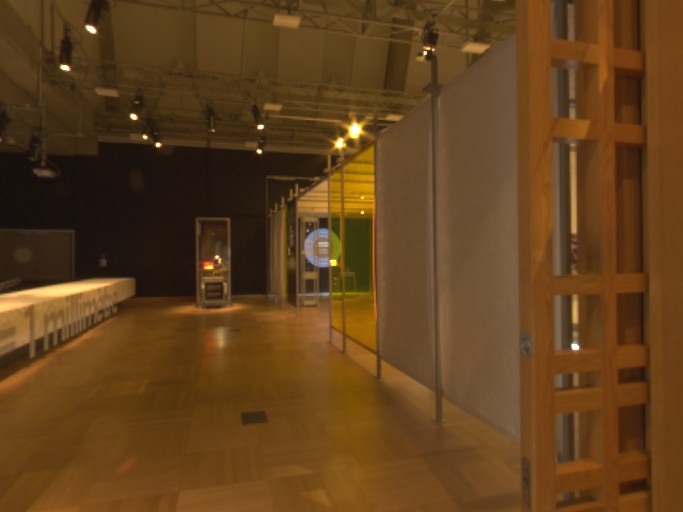}} & \parbox[c]{\dimexpr(\linewidth-10\tabcolsep)/6\relax}{\begin{tabular}[c]{@{}c@{}}\includegraphics[width=\linewidth]{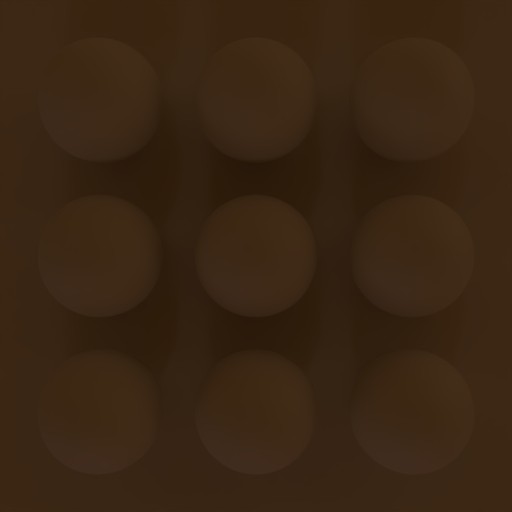}\\[1pt]\includegraphics[width=\linewidth]{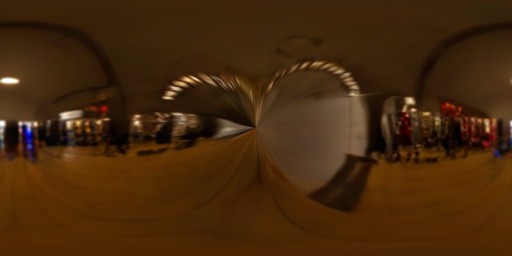}\end{tabular}} & \parbox[c]{\dimexpr(\linewidth-10\tabcolsep)/6\relax}{\begin{tabular}[c]{@{}c@{}}\includegraphics[width=\linewidth]{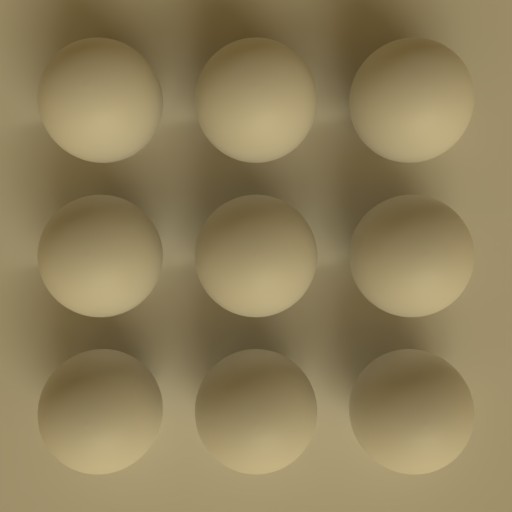}\\[1pt]\includegraphics[width=\linewidth]{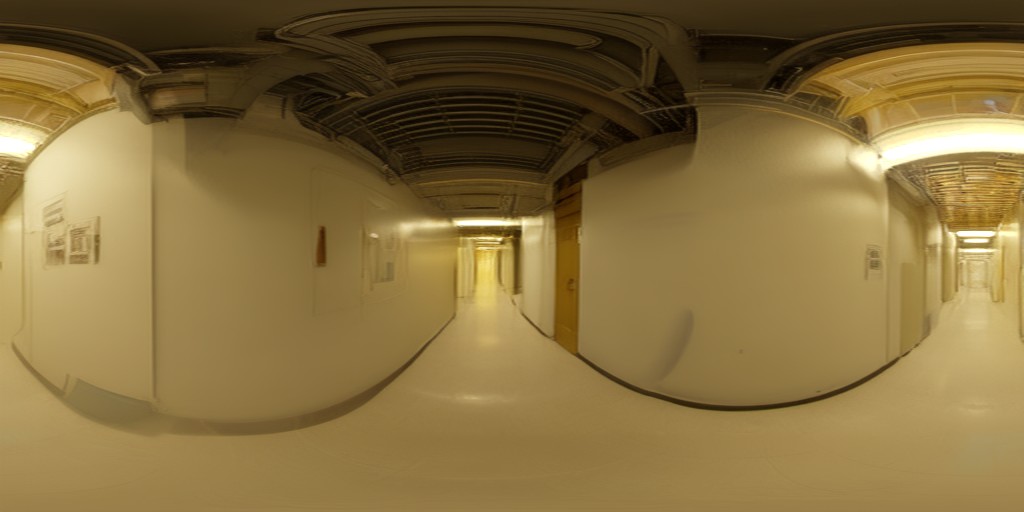}\end{tabular}} & \parbox[c]{\dimexpr(\linewidth-10\tabcolsep)/6\relax}{\begin{tabular}[c]{@{}c@{}}\includegraphics[width=\linewidth]{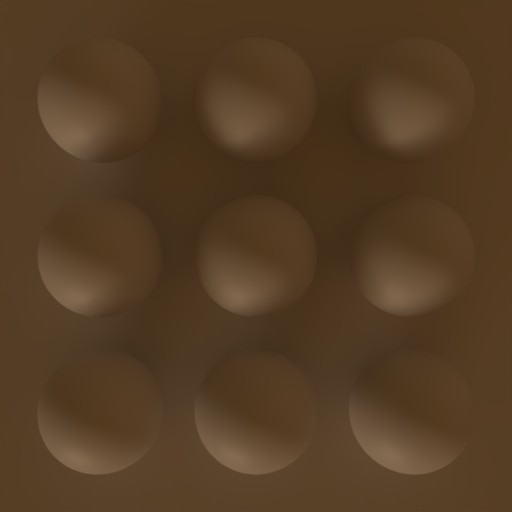}\\[1pt]\includegraphics[width=\linewidth]{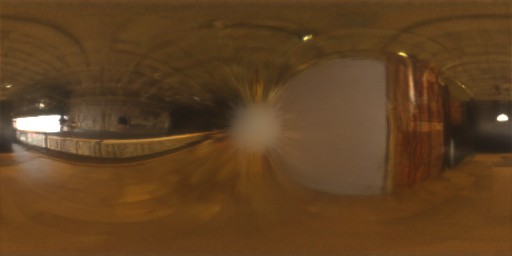}\end{tabular}} & \parbox[c]{\dimexpr(\linewidth-10\tabcolsep)/6\relax}{\begin{tabular}[c]{@{}c@{}}\includegraphics[width=\linewidth]{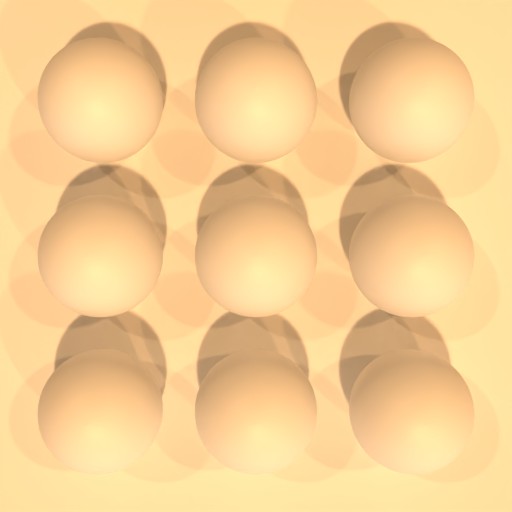}\\[1pt]\includegraphics[width=\linewidth]{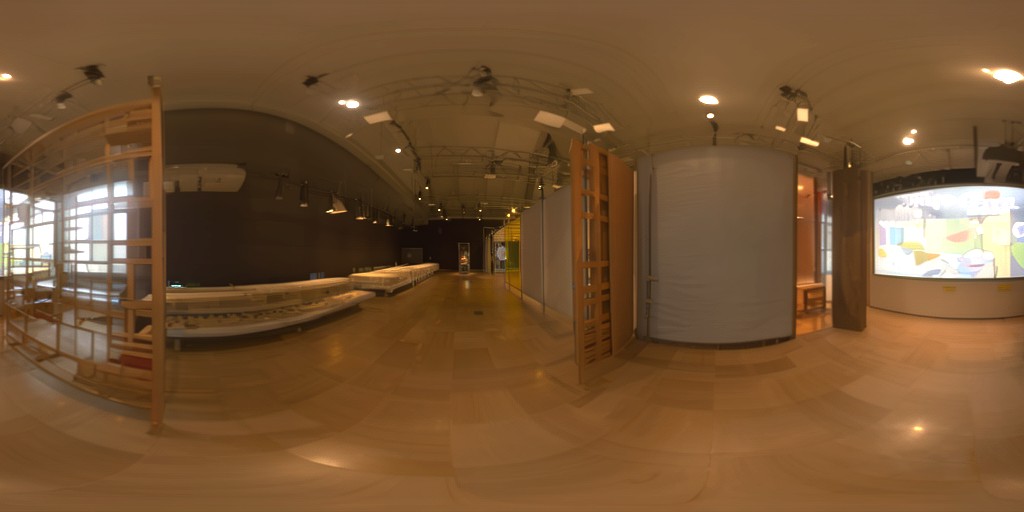}\end{tabular}} & \parbox[c]{\dimexpr(\linewidth-10\tabcolsep)/6\relax}{\begin{tabular}[c]{@{}c@{}}\includegraphics[width=\linewidth]{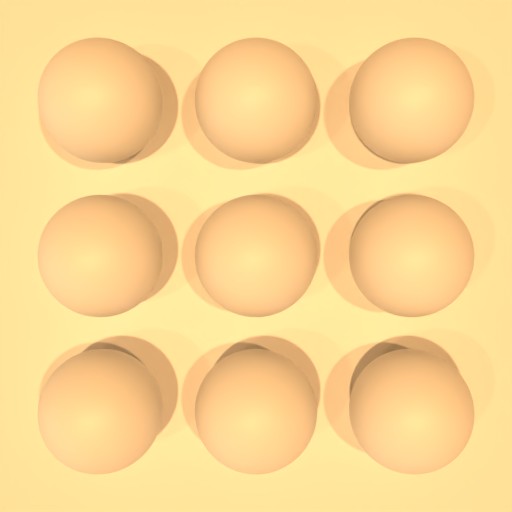}\\[1pt]\includegraphics[width=\linewidth]{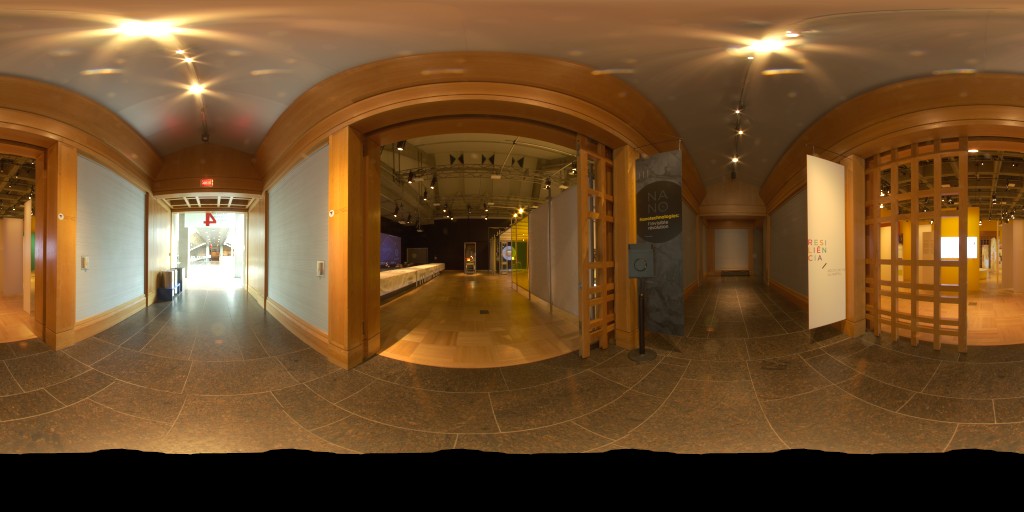}\end{tabular}} \\
\addlinespace[2pt]
\multicolumn{6}{c}{\scriptsize\textit{Laval Indoor}} \\
\midrule
\parbox[c]{\dimexpr(\linewidth-10\tabcolsep)/6\relax}{\includegraphics[width=\linewidth]{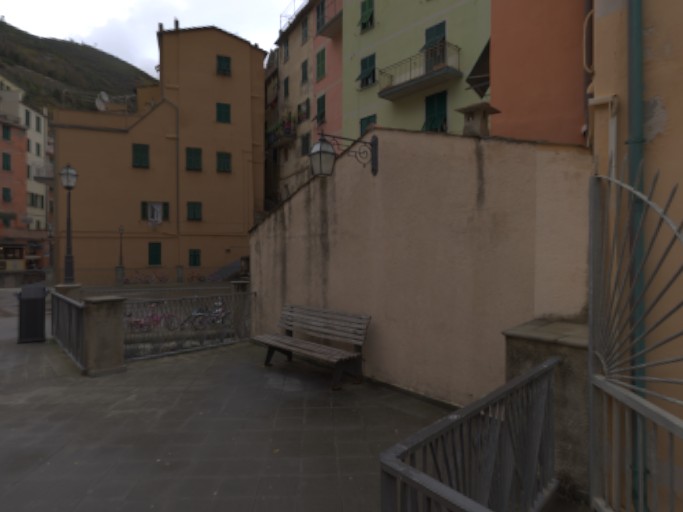}} & \parbox[c]{\dimexpr(\linewidth-10\tabcolsep)/6\relax}{\begin{tabular}[c]{@{}c@{}}\includegraphics[width=\linewidth]{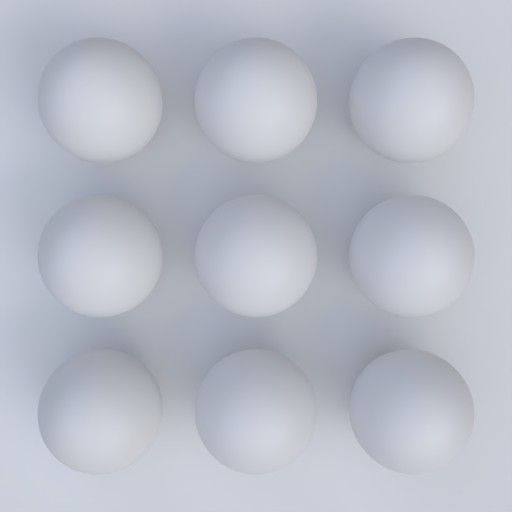}\\[1pt]\includegraphics[width=\linewidth]{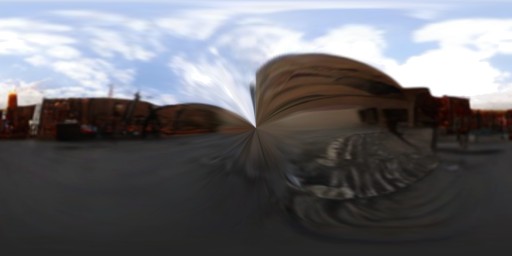}\end{tabular}} & \parbox[c]{\dimexpr(\linewidth-10\tabcolsep)/6\relax}{\begin{tabular}[c]{@{}c@{}}\includegraphics[width=\linewidth]{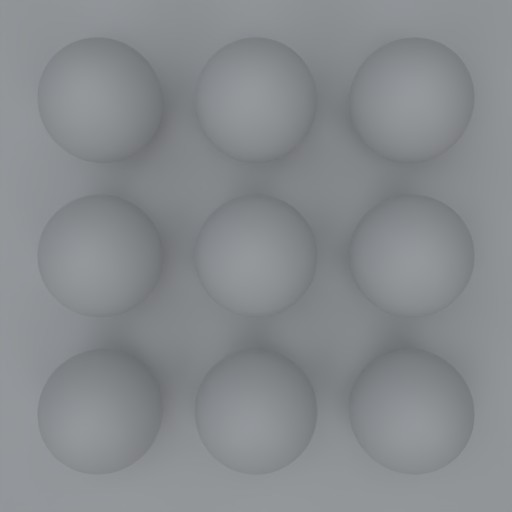}\\[1pt]\includegraphics[width=\linewidth]{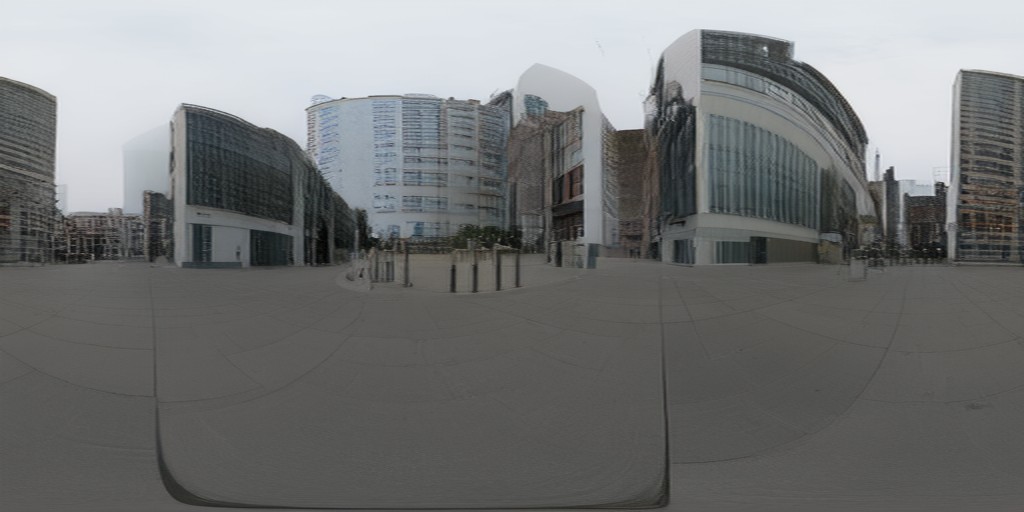}\end{tabular}} & \parbox[c]{\dimexpr(\linewidth-10\tabcolsep)/6\relax}{\begin{tabular}[c]{@{}c@{}}\includegraphics[width=\linewidth]{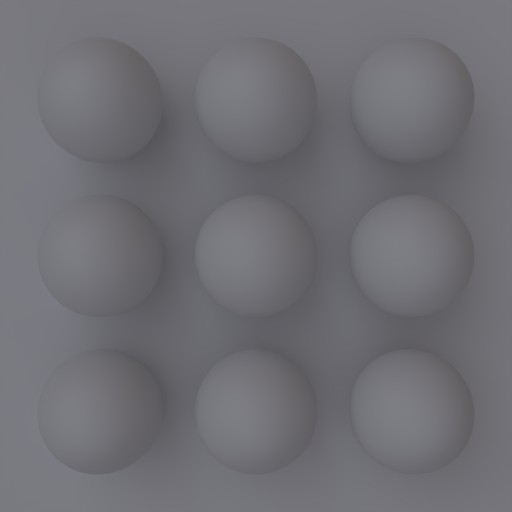}\\[1pt]\includegraphics[width=\linewidth]{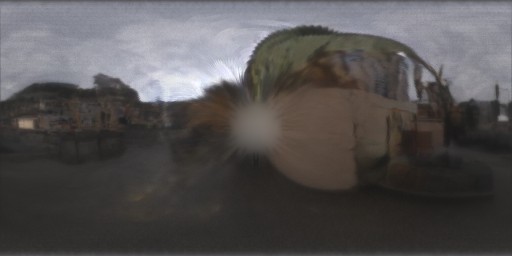}\end{tabular}} & \parbox[c]{\dimexpr(\linewidth-10\tabcolsep)/6\relax}{\begin{tabular}[c]{@{}c@{}}\includegraphics[width=\linewidth]{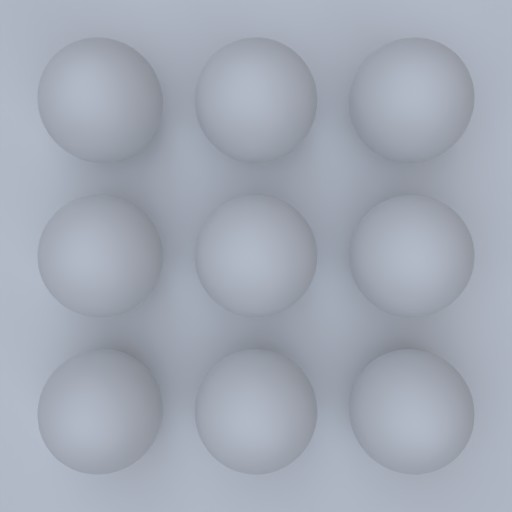}\\[1pt]\includegraphics[width=\linewidth]{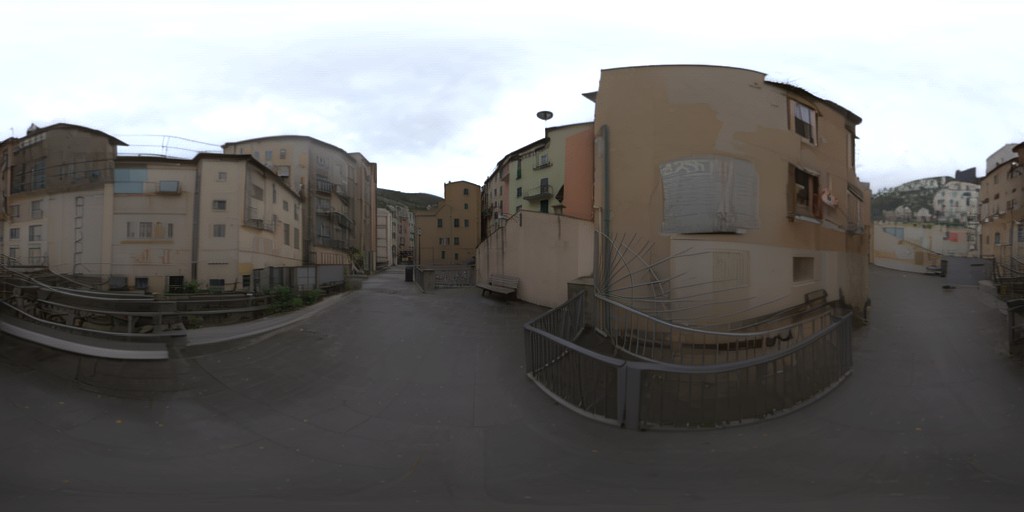}\end{tabular}} & \parbox[c]{\dimexpr(\linewidth-10\tabcolsep)/6\relax}{\begin{tabular}[c]{@{}c@{}}\includegraphics[width=\linewidth]{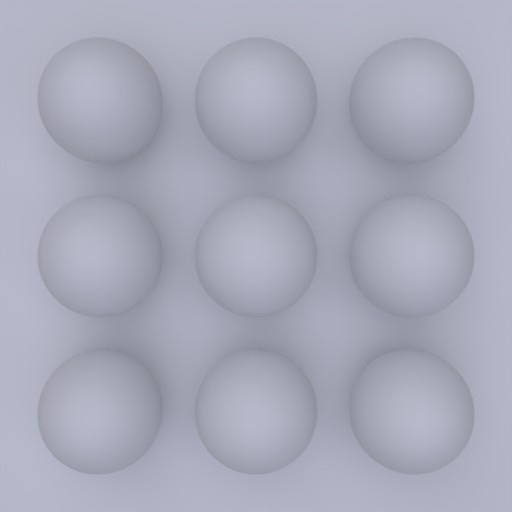}\\[1pt]\includegraphics[width=\linewidth]{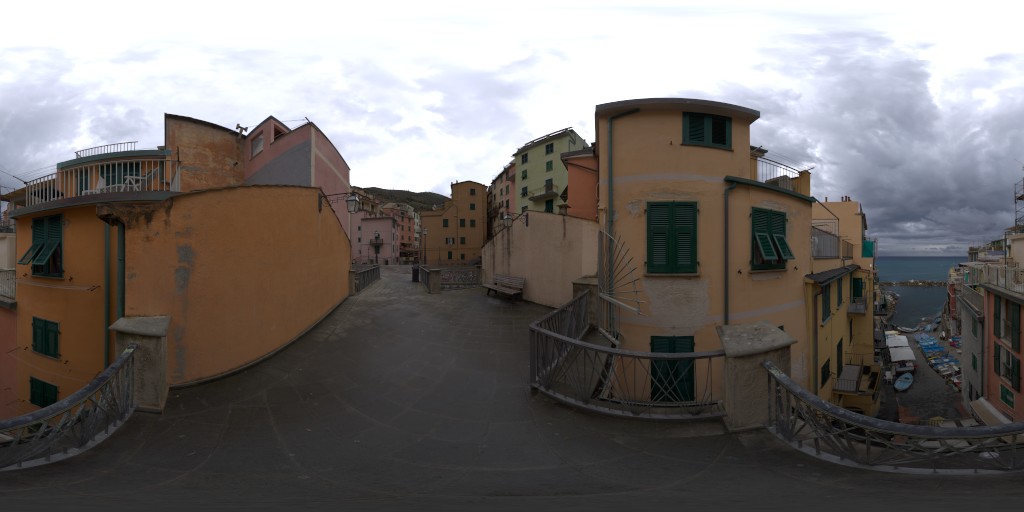}\end{tabular}} \\
\addlinespace[3pt]
\parbox[c]{\dimexpr(\linewidth-10\tabcolsep)/6\relax}{\includegraphics[width=\linewidth]{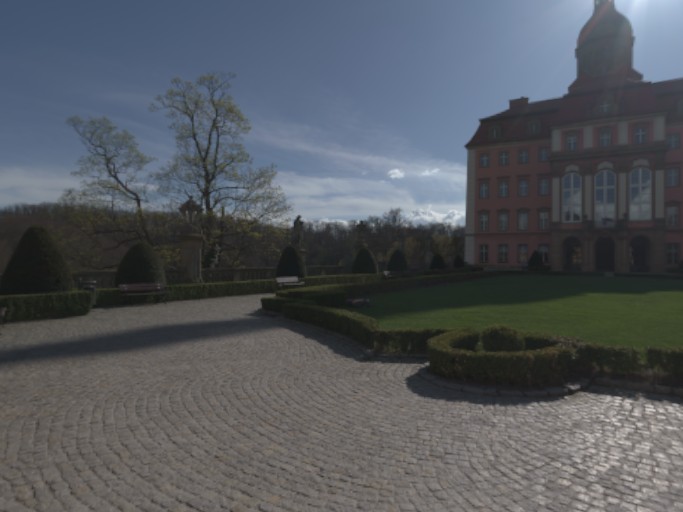}} & \parbox[c]{\dimexpr(\linewidth-10\tabcolsep)/6\relax}{\begin{tabular}[c]{@{}c@{}}\includegraphics[width=\linewidth]{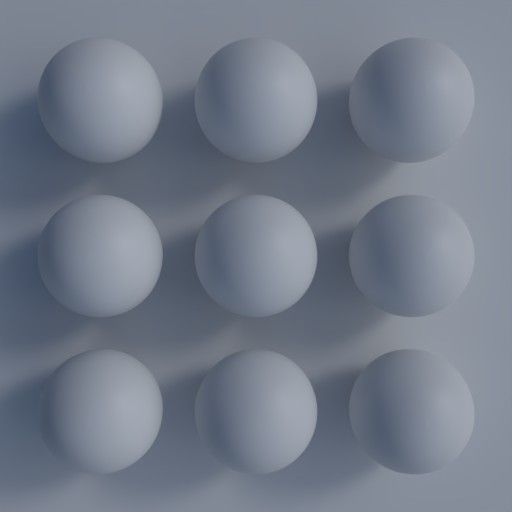}\\[1pt]\includegraphics[width=\linewidth]{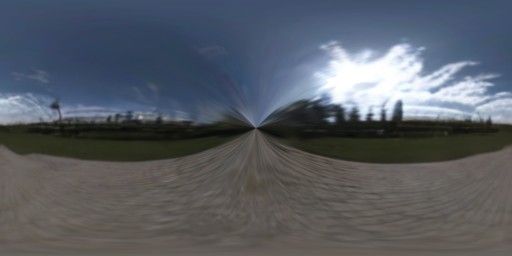}\end{tabular}} & \parbox[c]{\dimexpr(\linewidth-10\tabcolsep)/6\relax}{\begin{tabular}[c]{@{}c@{}}\includegraphics[width=\linewidth]{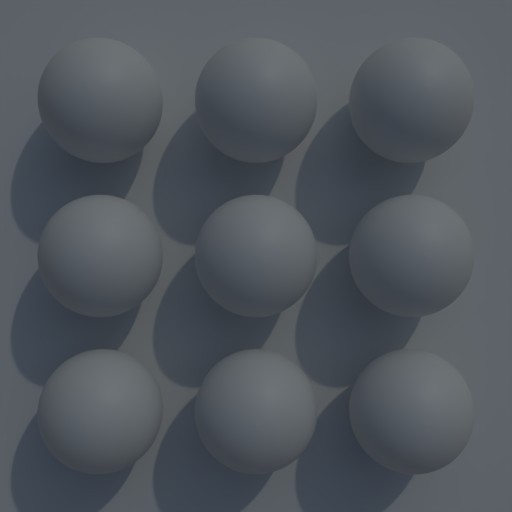}\\[1pt]\includegraphics[width=\linewidth]{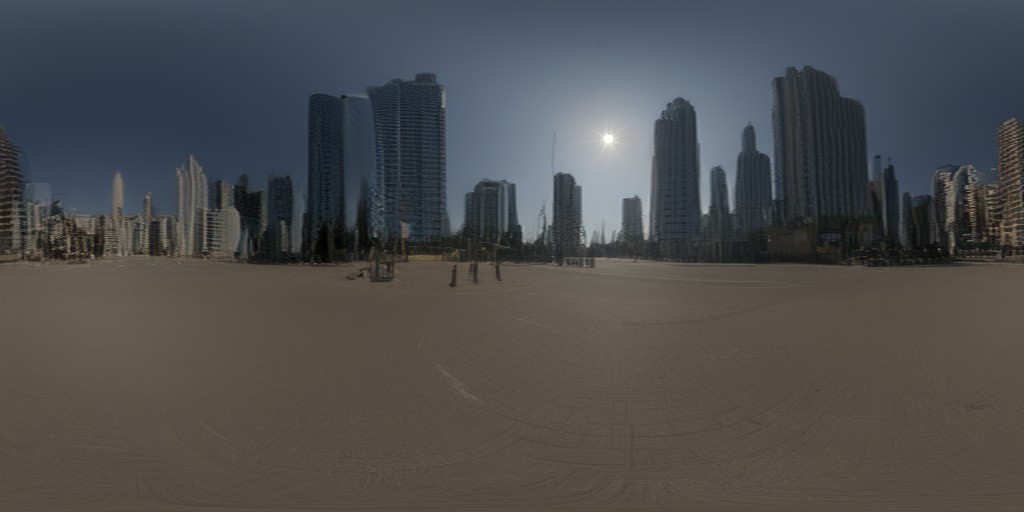}\end{tabular}} & \parbox[c]{\dimexpr(\linewidth-10\tabcolsep)/6\relax}{\begin{tabular}[c]{@{}c@{}}\includegraphics[width=\linewidth]{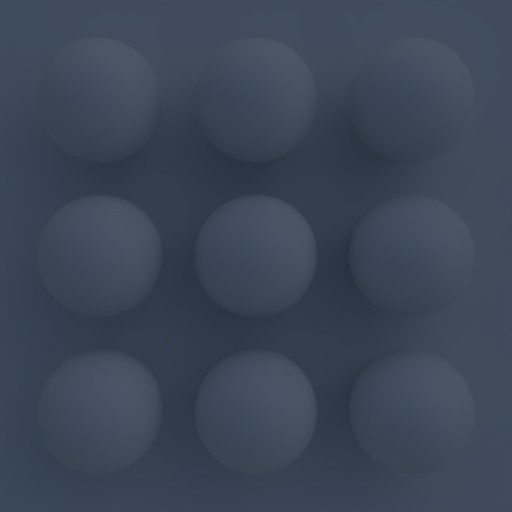}\\[1pt]\includegraphics[width=\linewidth]{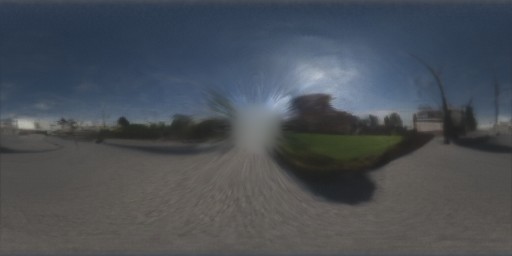}\end{tabular}} & \parbox[c]{\dimexpr(\linewidth-10\tabcolsep)/6\relax}{\begin{tabular}[c]{@{}c@{}}\includegraphics[width=\linewidth]{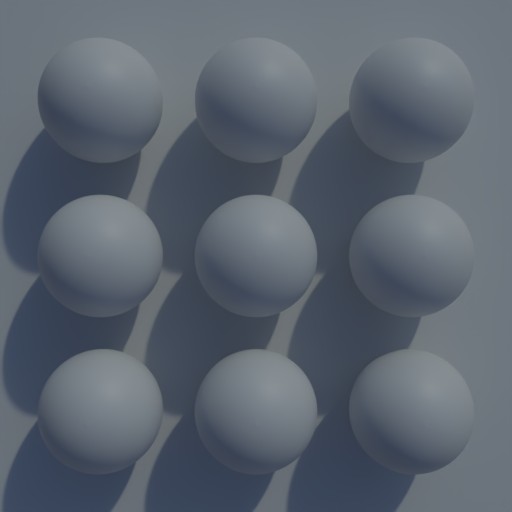}\\[1pt]\includegraphics[width=\linewidth]{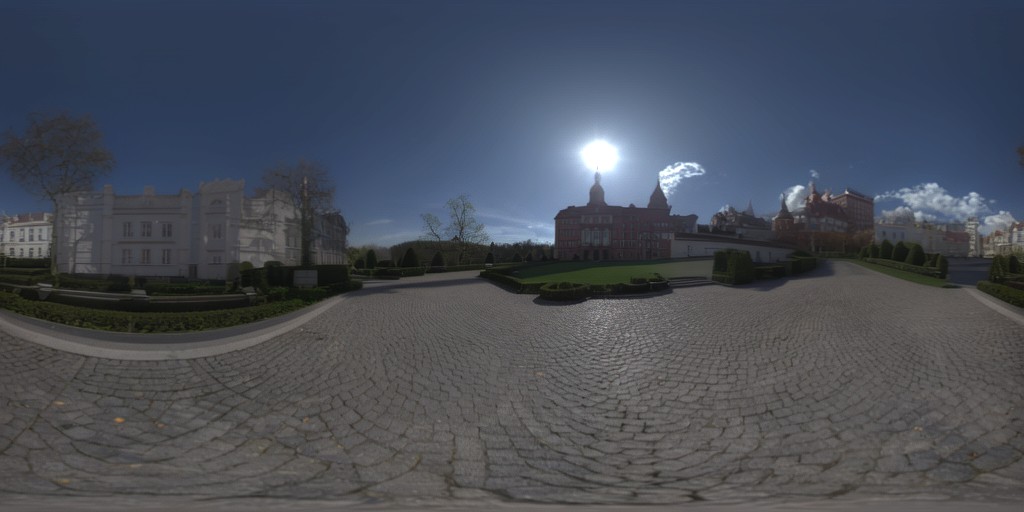}\end{tabular}} & \parbox[c]{\dimexpr(\linewidth-10\tabcolsep)/6\relax}{\begin{tabular}[c]{@{}c@{}}\includegraphics[width=\linewidth]{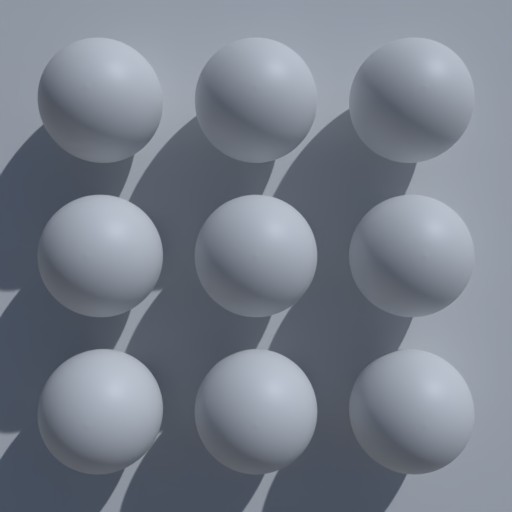}\\[1pt]\includegraphics[width=\linewidth]{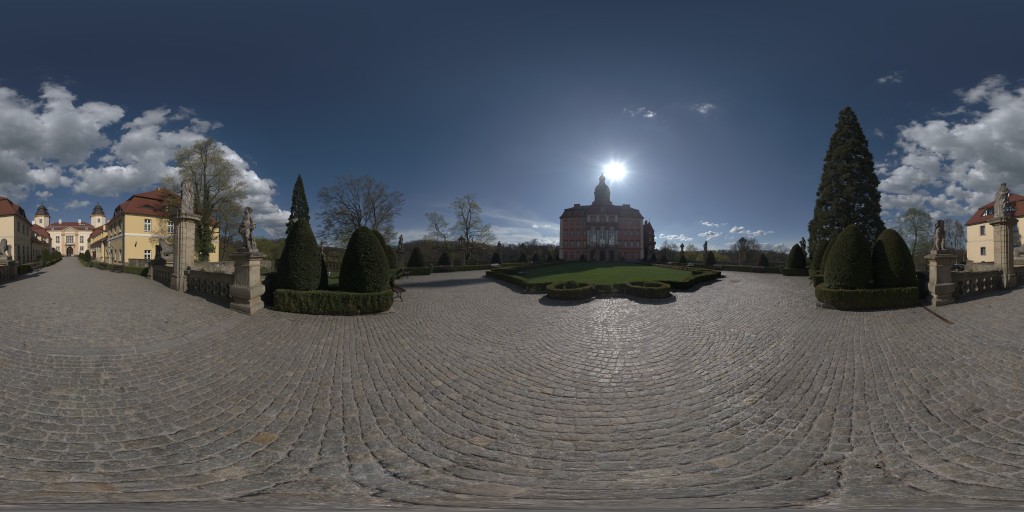}\end{tabular}} \\
\addlinespace[3pt]
\parbox[c]{\dimexpr(\linewidth-10\tabcolsep)/6\relax}{\includegraphics[width=\linewidth]{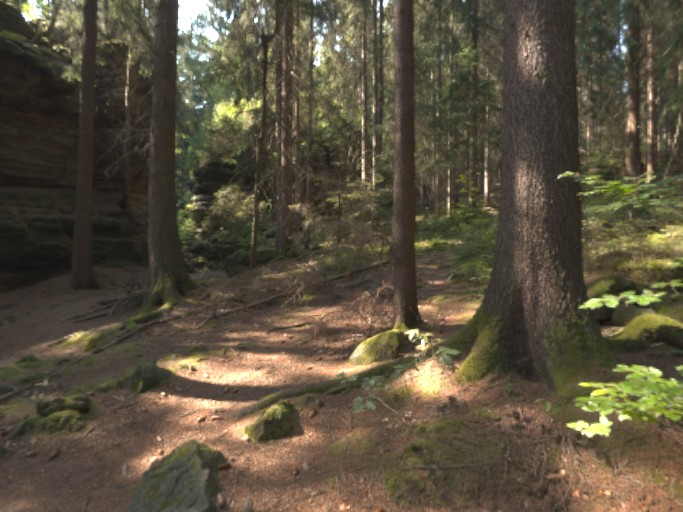}} & \parbox[c]{\dimexpr(\linewidth-10\tabcolsep)/6\relax}{\begin{tabular}[c]{@{}c@{}}\includegraphics[width=\linewidth]{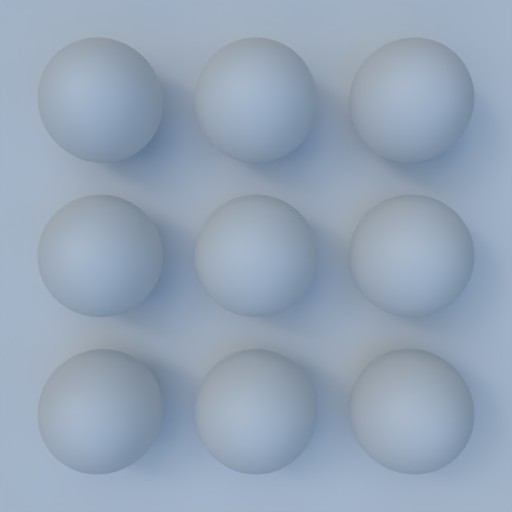}\\[1pt]\includegraphics[width=\linewidth]{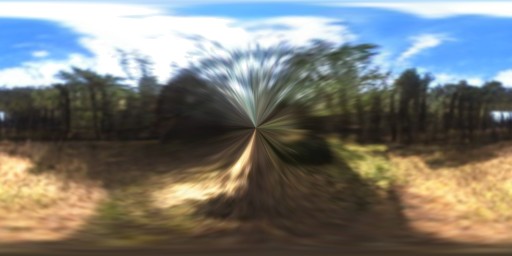}\end{tabular}} & \parbox[c]{\dimexpr(\linewidth-10\tabcolsep)/6\relax}{\begin{tabular}[c]{@{}c@{}}\includegraphics[width=\linewidth]{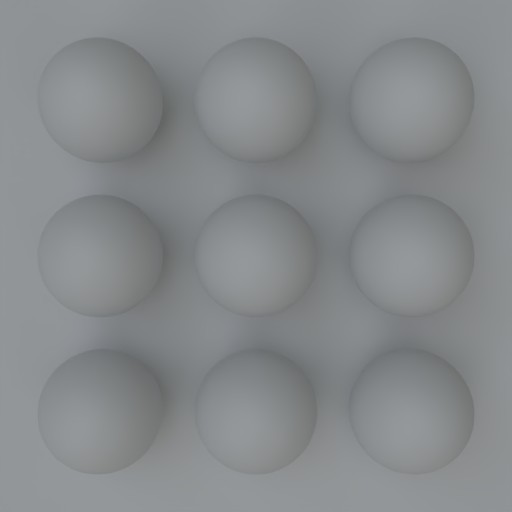}\\[1pt]\includegraphics[width=\linewidth]{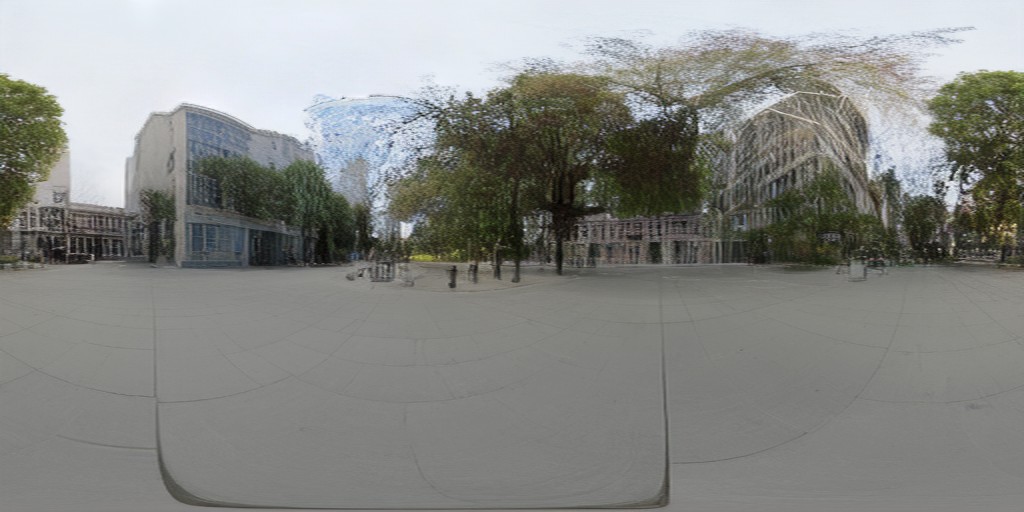}\end{tabular}} & \parbox[c]{\dimexpr(\linewidth-10\tabcolsep)/6\relax}{\begin{tabular}[c]{@{}c@{}}\includegraphics[width=\linewidth]{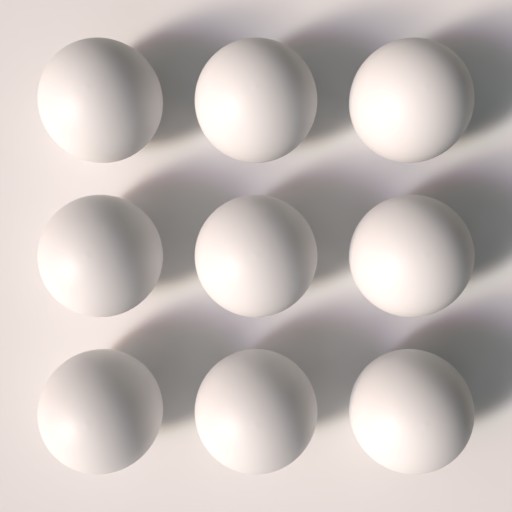}\\[1pt]\includegraphics[width=\linewidth]{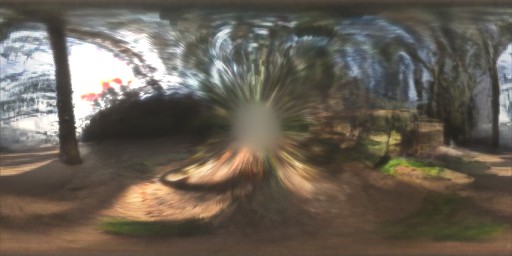}\end{tabular}} & \parbox[c]{\dimexpr(\linewidth-10\tabcolsep)/6\relax}{\begin{tabular}[c]{@{}c@{}}\includegraphics[width=\linewidth]{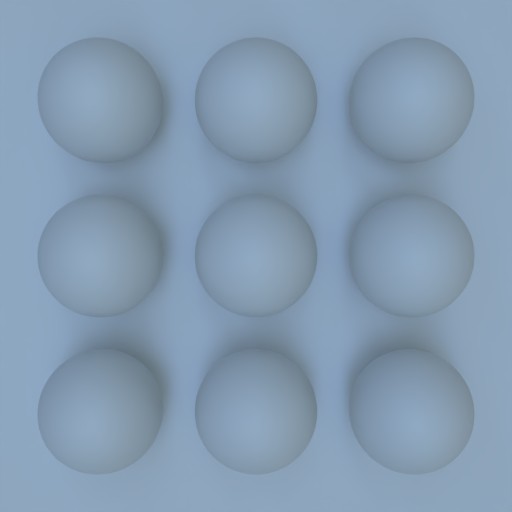}\\[1pt]\includegraphics[width=\linewidth]{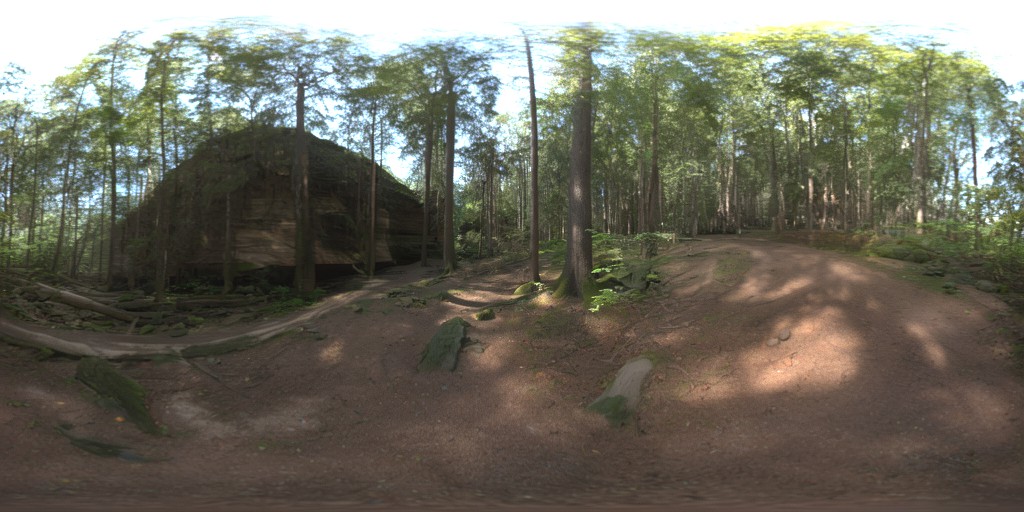}\end{tabular}} & \parbox[c]{\dimexpr(\linewidth-10\tabcolsep)/6\relax}{\begin{tabular}[c]{@{}c@{}}\includegraphics[width=\linewidth]{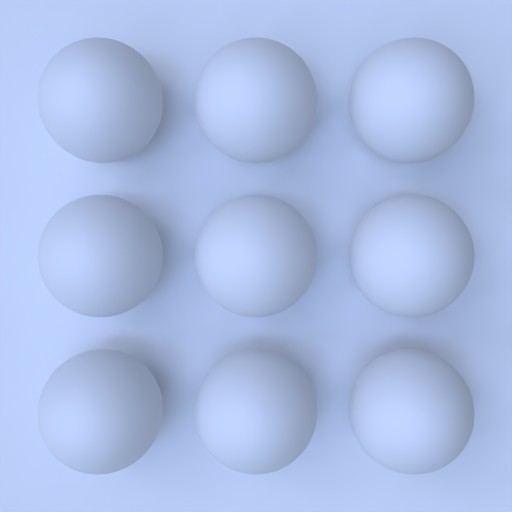}\\[1pt]\includegraphics[width=\linewidth]{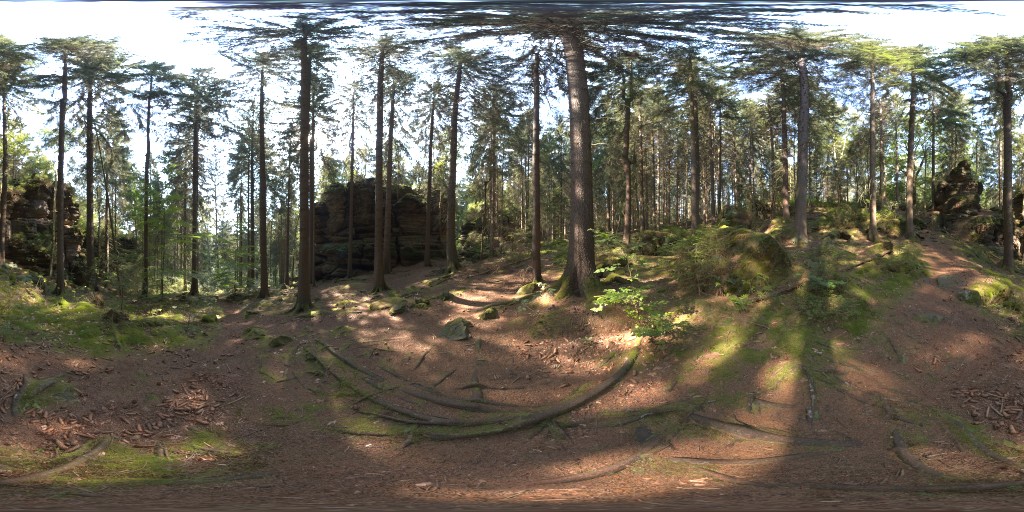}\end{tabular}} \\
\addlinespace[3pt]
\parbox[c]{\dimexpr(\linewidth-10\tabcolsep)/6\relax}{\includegraphics[width=\linewidth]{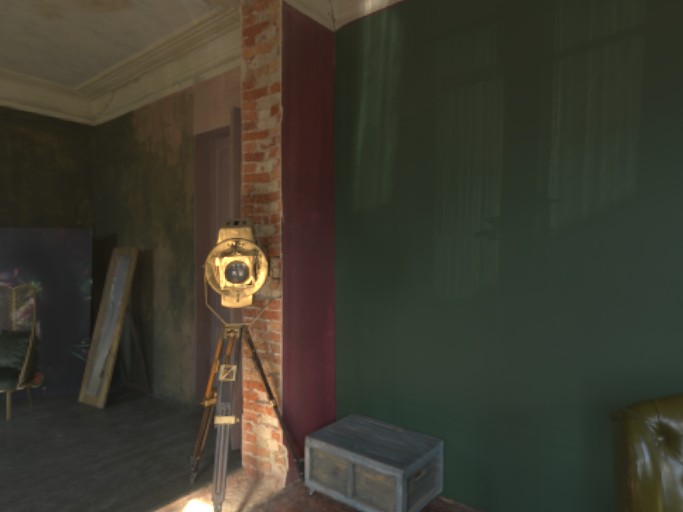}} & \parbox[c]{\dimexpr(\linewidth-10\tabcolsep)/6\relax}{\begin{tabular}[c]{@{}c@{}}\includegraphics[width=\linewidth]{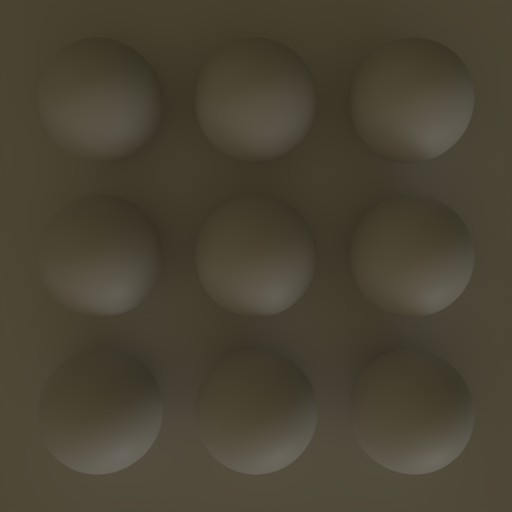}\\[1pt]\includegraphics[width=\linewidth]{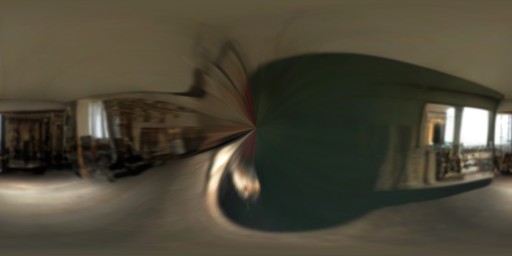}\end{tabular}} & \parbox[c]{\dimexpr(\linewidth-10\tabcolsep)/6\relax}{\begin{tabular}[c]{@{}c@{}}\includegraphics[width=\linewidth]{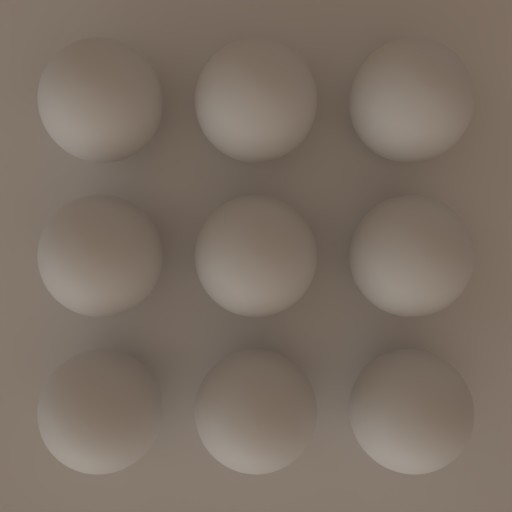}\\[1pt]\includegraphics[width=\linewidth]{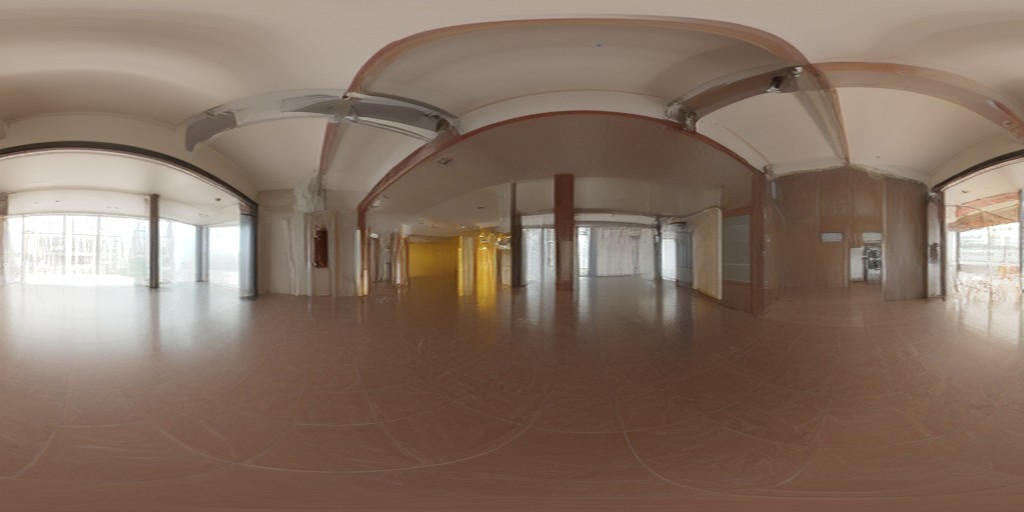}\end{tabular}} & \parbox[c]{\dimexpr(\linewidth-10\tabcolsep)/6\relax}{\begin{tabular}[c]{@{}c@{}}\includegraphics[width=\linewidth]{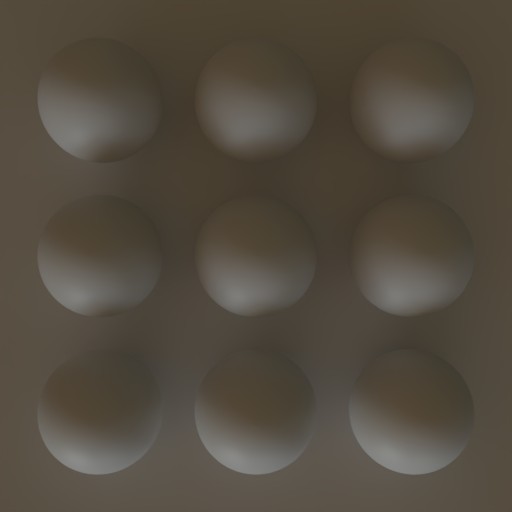}\\[1pt]\includegraphics[width=\linewidth]{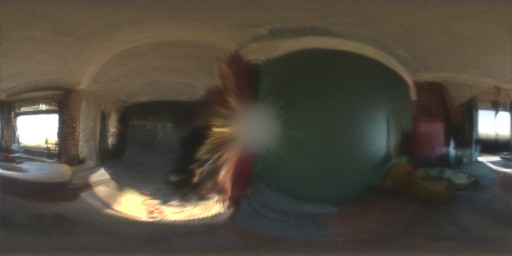}\end{tabular}} & \parbox[c]{\dimexpr(\linewidth-10\tabcolsep)/6\relax}{\begin{tabular}[c]{@{}c@{}}\includegraphics[width=\linewidth]{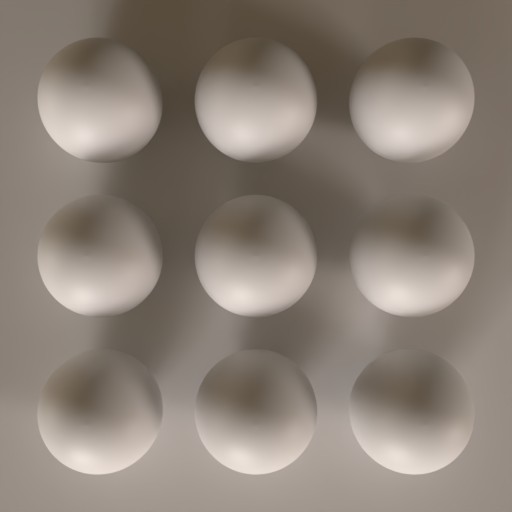}\\[1pt]\includegraphics[width=\linewidth]{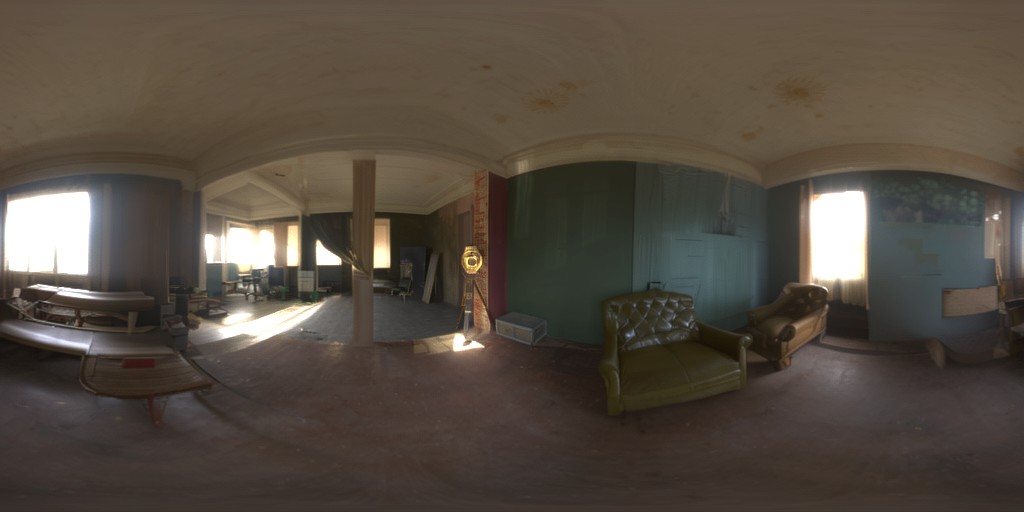}\end{tabular}} & \parbox[c]{\dimexpr(\linewidth-10\tabcolsep)/6\relax}{\begin{tabular}[c]{@{}c@{}}\includegraphics[width=\linewidth]{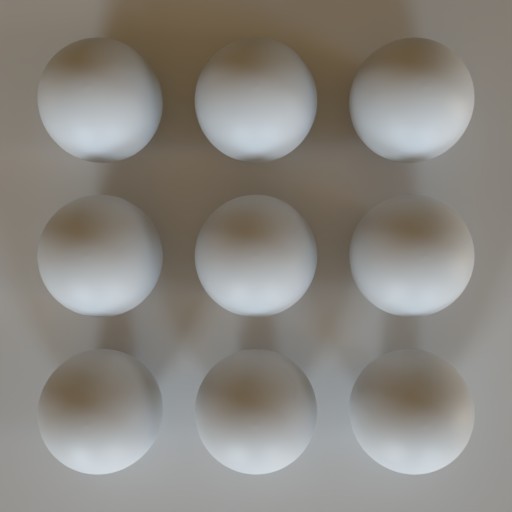}\\[1pt]\includegraphics[width=\linewidth]{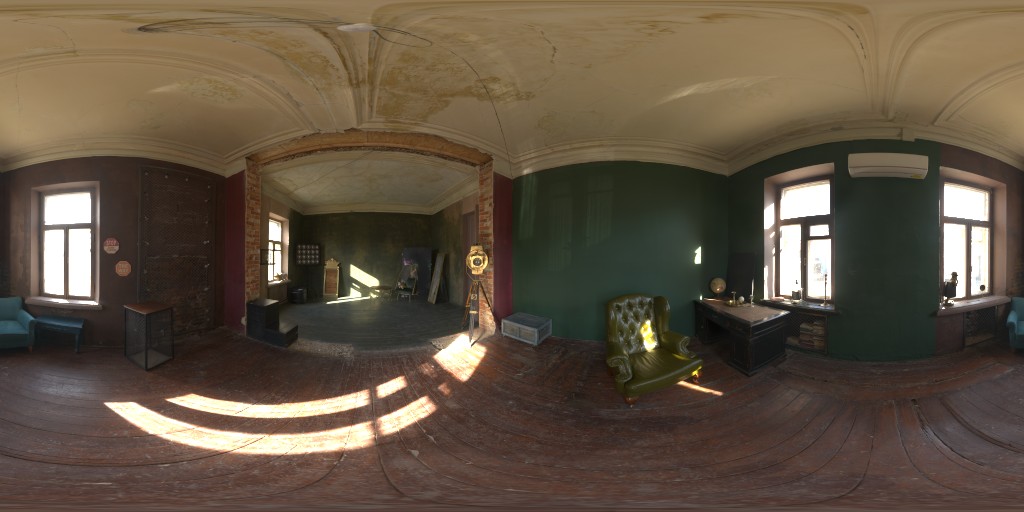}\end{tabular}} \\
\addlinespace[2pt]
\multicolumn{6}{c}{\scriptsize\textit{Poly Haven}} \\
\end{tabular}
\endgroup
\caption{Qualitative lighting estimation on the Laval Indoor and Poly Haven datasets. For each input crop, we show the estimated environment map and a nine-sphere synthetic scene lit by it.}
\vspace{-4mm}
\label{fig:lighting-images}
\end{figure}

\subsection{Light understanding}

We evaluate our lighting understanding model via the accuracy of its predicted ASGs in \cref{tab:asg-lighting}. Here, ``Recall@30'' is the fraction of matched light sources within 30\textdegree{}. For Hungarian-matched pairs, we report the average direction error (``Dir.''), the absolute log-intensity error (``Log-I''), and the intersection-over-union of the two lobes' shape projected in equirectangular space (``Shape IoU''). Metrics are averaged over datasets, weighted by the number of views.

The evaluation is split into two parts. First, in \cref{tab:asg-lighting} (top) we compare against methods that directly predict parametric lighting: EverLight \cite{dastjerdi2023everlight}, which predicts isotropic spherical Gaussians, and UniLight \cite{zhang2026unilight}, which predicts 3rd-order spherical harmonics (SH). To score SH with a similar protocol, we fit ASGs to their non-negative SH reconstructions. Our model retrieves more than twice as many lights as baseline methods, with lower direction and intensity errors.
Second, in \cref{tab:asg-lighting} (bottom) we compare our generation model to environment–map generation methods, by extracting ASGs from each prediction using the same procedure as in \cref{paragraph: Real training data}.
%

\begin{figure*}[t]
\centering
\begingroup
\setlength{\tabcolsep}{1pt}
\renewcommand{\arraystretch}{0}
\begin{tabular}{@{}c@{\hspace{2pt}}c@{}}
 & \begin{tabular}[c]{@{}cccccccc@{}}
\parbox[c]{\dimexpr(\linewidth-1.2em-2pt-14\tabcolsep)*1/8\relax}{\centering\resizebox{\ifdim\width>\linewidth\linewidth\else\width\fi}{!}{\scriptsize Input}} & \parbox[c]{\dimexpr(\linewidth-1.2em-2pt-14\tabcolsep)*1/8\relax}{\centering\resizebox{\ifdim\width>\linewidth\linewidth\else\width\fi}{!}{\scriptsize Input lighting}} & \parbox[c]{\dimexpr(\linewidth-1.2em-2pt-14\tabcolsep)*1/8\relax}{\centering\resizebox{\ifdim\width>\linewidth\linewidth\else\width\fi}{!}{\scriptsize Target lighting}} & \parbox[c]{\dimexpr(\linewidth-1.2em-2pt-14\tabcolsep)*1/8\relax}{\centering\resizebox{\ifdim\width>\linewidth\linewidth\else\width\fi}{!}{\scriptsize Qwen-Image-Edit}} & \parbox[c]{\dimexpr(\linewidth-1.2em-2pt-14\tabcolsep)*1/8\relax}{\centering\resizebox{\ifdim\width>\linewidth\linewidth\else\width\fi}{!}{\scriptsize FLUX.2 Klein}} & \parbox[c]{\dimexpr(\linewidth-1.2em-2pt-14\tabcolsep)*1/8\relax}{\centering\resizebox{\ifdim\width>\linewidth\linewidth\else\width\fi}{!}{\scriptsize SyncLight}} & \parbox[c]{\dimexpr(\linewidth-1.2em-2pt-14\tabcolsep)*1/8\relax}{\centering\resizebox{\ifdim\width>\linewidth\linewidth\else\width\fi}{!}{\scriptsize \method (ours)}} & \parbox[c]{\dimexpr(\linewidth-1.2em-2pt-14\tabcolsep)*1/8\relax}{\centering\resizebox{\ifdim\width>\linewidth\linewidth\else\width\fi}{!}{\scriptsize Ground truth}} \\
\end{tabular} \\
\addlinespace[2pt]
\parbox[c]{1.2em}{\centering\rotatebox[origin=c]{90}{\scriptsize In-frame target}} & \begin{tabular}[c]{@{}cccccccc@{}}
\parbox[c]{\dimexpr(\linewidth-1.2em-2pt-14\tabcolsep)*1/8\relax}{\includegraphics[width=\linewidth]{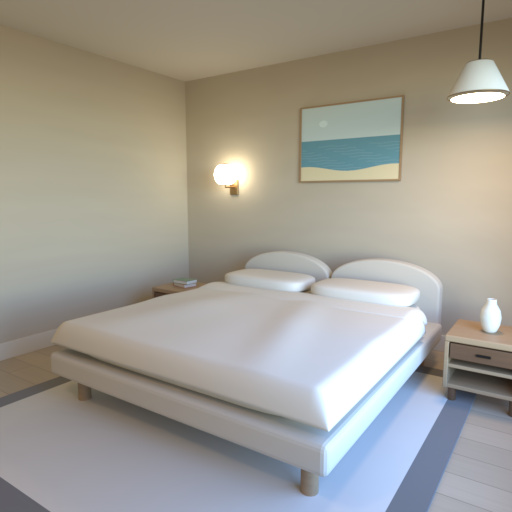}} & \parbox[c]{\dimexpr(\linewidth-1.2em-2pt-14\tabcolsep)*1/8\relax}{\includegraphics[width=\linewidth]{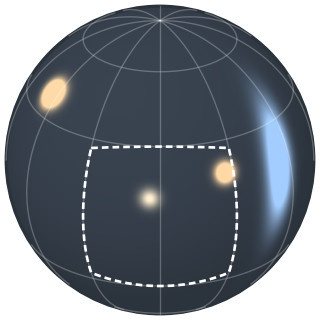}} & \parbox[c]{\dimexpr(\linewidth-1.2em-2pt-14\tabcolsep)*1/8\relax}{\includegraphics[width=\linewidth]{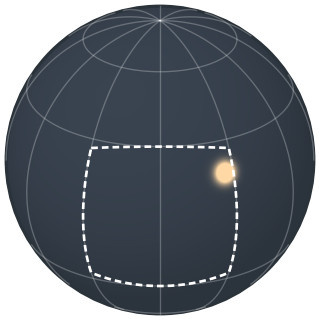}} & \parbox[c]{\dimexpr(\linewidth-1.2em-2pt-14\tabcolsep)*1/8\relax}{\includegraphics[width=\linewidth]{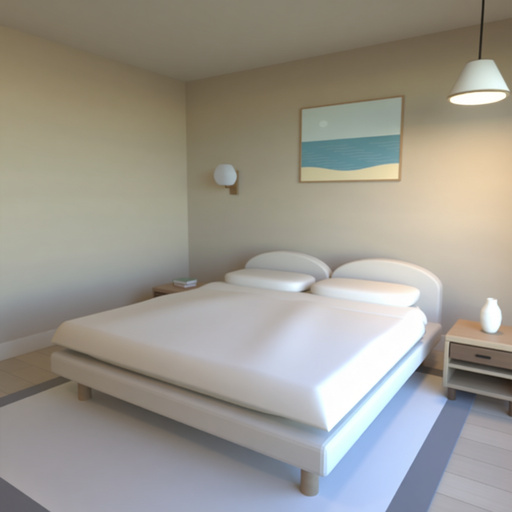}} & \parbox[c]{\dimexpr(\linewidth-1.2em-2pt-14\tabcolsep)*1/8\relax}{\includegraphics[width=\linewidth]{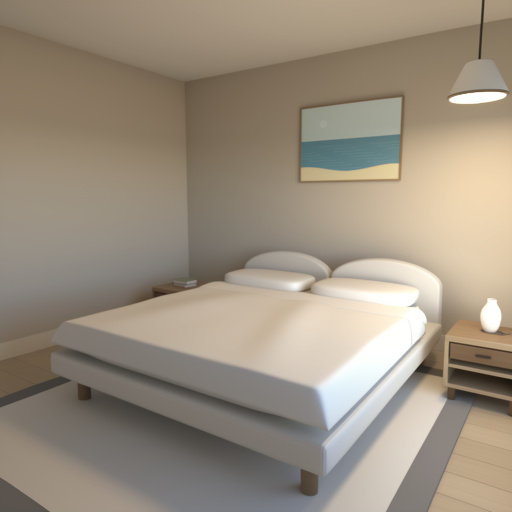}} & \parbox[c]{\dimexpr(\linewidth-1.2em-2pt-14\tabcolsep)*1/8\relax}{\includegraphics[width=\linewidth]{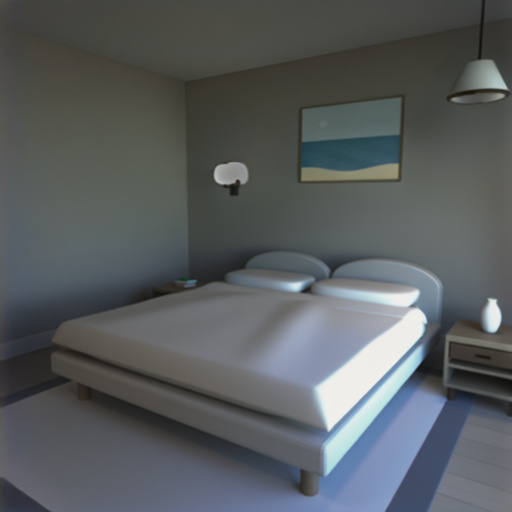}} & \parbox[c]{\dimexpr(\linewidth-1.2em-2pt-14\tabcolsep)*1/8\relax}{\includegraphics[width=\linewidth]{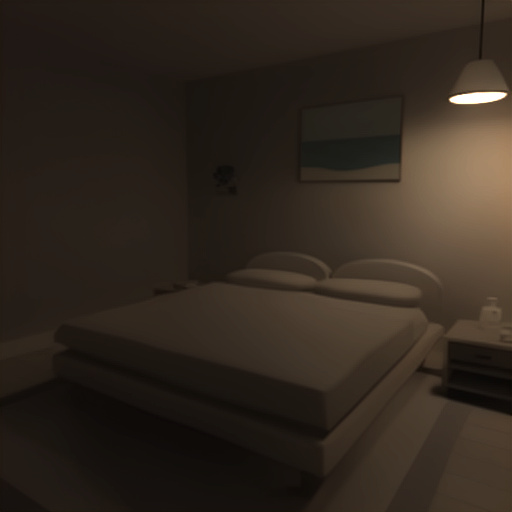}} & \parbox[c]{\dimexpr(\linewidth-1.2em-2pt-14\tabcolsep)*1/8\relax}{\includegraphics[width=\linewidth]{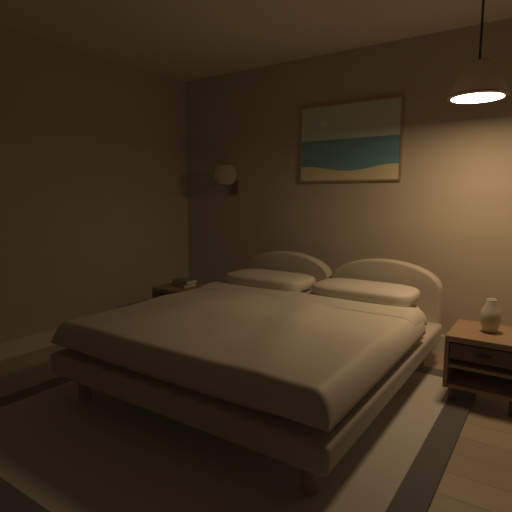}} \\
\addlinespace[3pt]
\parbox[c]{\dimexpr(\linewidth-1.2em-2pt-14\tabcolsep)*1/8\relax}{\includegraphics[width=\linewidth]{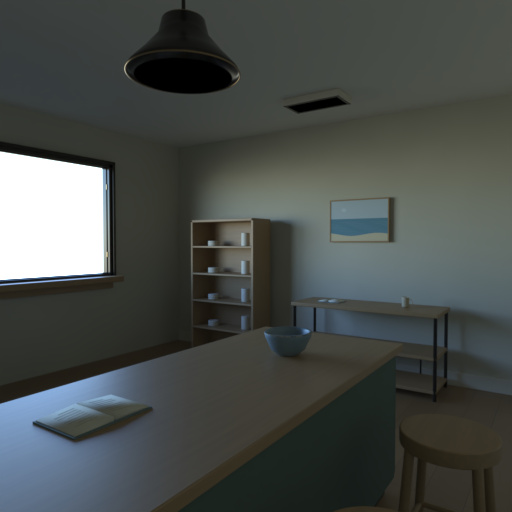}} & \parbox[c]{\dimexpr(\linewidth-1.2em-2pt-14\tabcolsep)*1/8\relax}{\includegraphics[width=\linewidth]{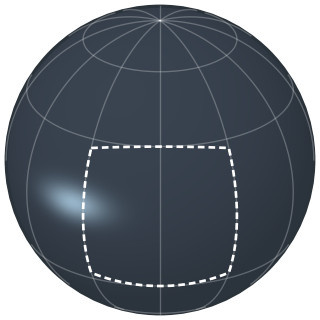}} & \parbox[c]{\dimexpr(\linewidth-1.2em-2pt-14\tabcolsep)*1/8\relax}{\includegraphics[width=\linewidth]{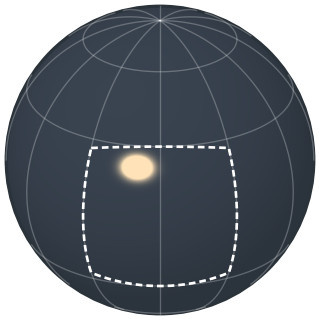}} & \parbox[c]{\dimexpr(\linewidth-1.2em-2pt-14\tabcolsep)*1/8\relax}{\includegraphics[width=\linewidth]{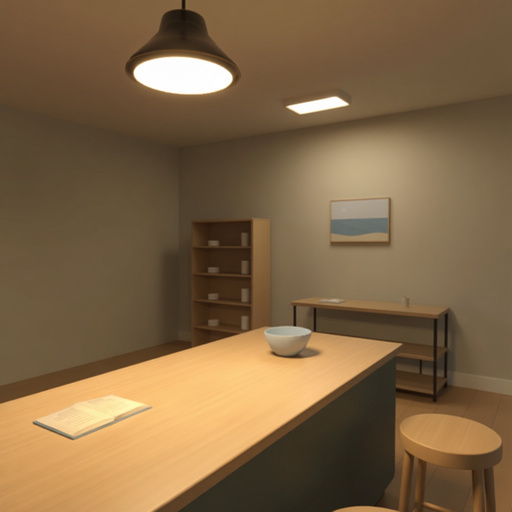}} & \parbox[c]{\dimexpr(\linewidth-1.2em-2pt-14\tabcolsep)*1/8\relax}{\includegraphics[width=\linewidth]{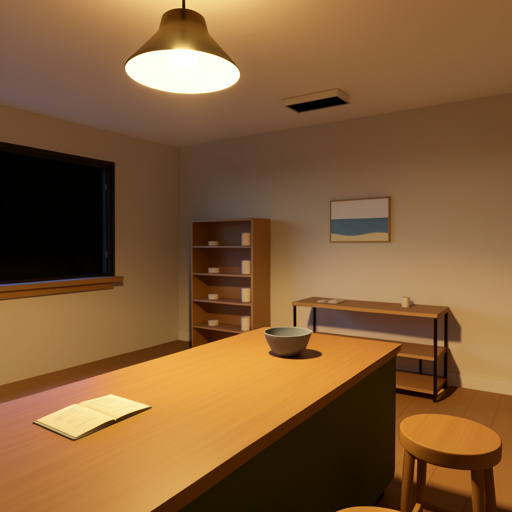}} & \parbox[c]{\dimexpr(\linewidth-1.2em-2pt-14\tabcolsep)*1/8\relax}{\includegraphics[width=\linewidth]{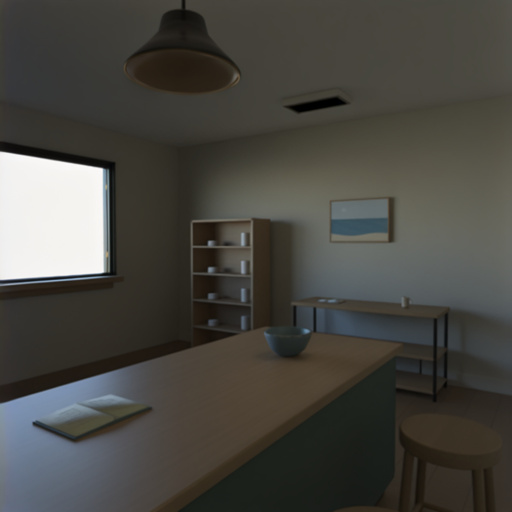}} & \parbox[c]{\dimexpr(\linewidth-1.2em-2pt-14\tabcolsep)*1/8\relax}{\includegraphics[width=\linewidth]{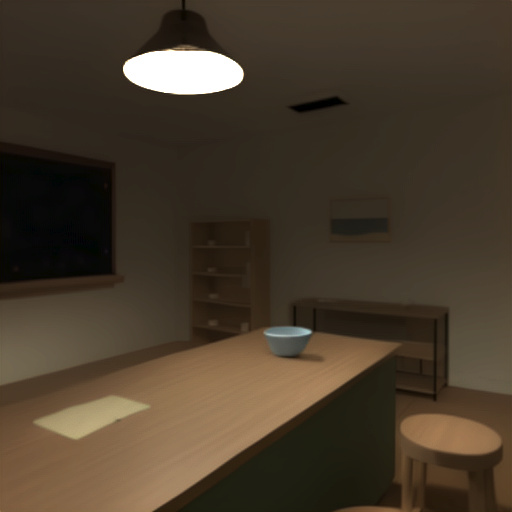}} & \parbox[c]{\dimexpr(\linewidth-1.2em-2pt-14\tabcolsep)*1/8\relax}{\includegraphics[width=\linewidth]{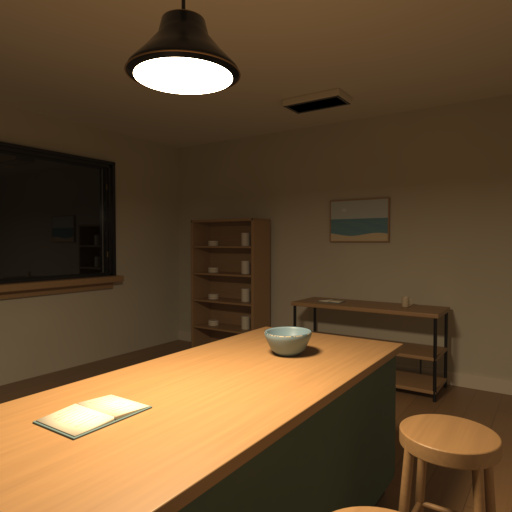}} \\
\addlinespace[3pt]
\parbox[c]{\dimexpr(\linewidth-1.2em-2pt-14\tabcolsep)*1/8\relax}{\includegraphics[width=\linewidth]{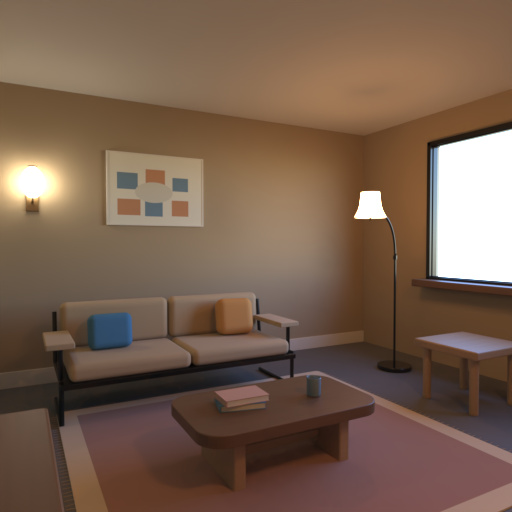}} & \parbox[c]{\dimexpr(\linewidth-1.2em-2pt-14\tabcolsep)*1/8\relax}{\includegraphics[width=\linewidth]{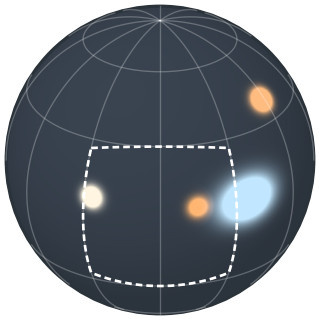}} & \parbox[c]{\dimexpr(\linewidth-1.2em-2pt-14\tabcolsep)*1/8\relax}{\includegraphics[width=\linewidth]{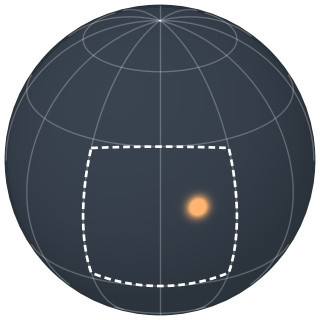}} & \parbox[c]{\dimexpr(\linewidth-1.2em-2pt-14\tabcolsep)*1/8\relax}{\includegraphics[width=\linewidth]{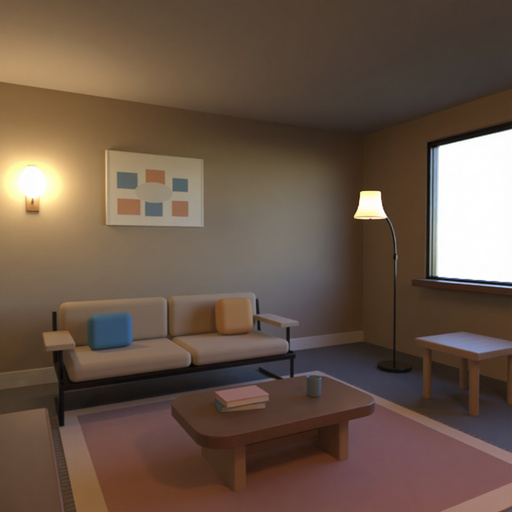}} & \parbox[c]{\dimexpr(\linewidth-1.2em-2pt-14\tabcolsep)*1/8\relax}{\includegraphics[width=\linewidth]{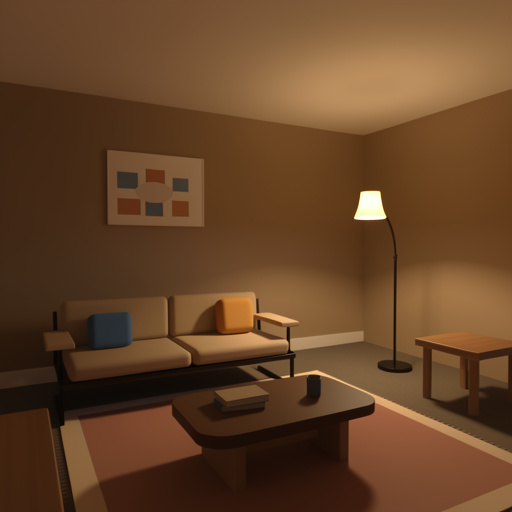}} & \parbox[c]{\dimexpr(\linewidth-1.2em-2pt-14\tabcolsep)*1/8\relax}{\includegraphics[width=\linewidth]{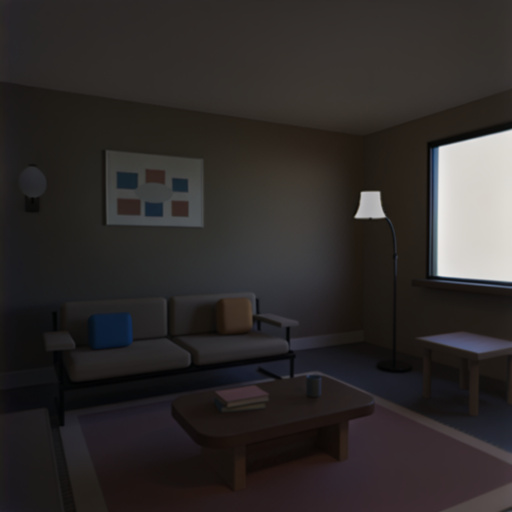}} & \parbox[c]{\dimexpr(\linewidth-1.2em-2pt-14\tabcolsep)*1/8\relax}{\includegraphics[width=\linewidth]{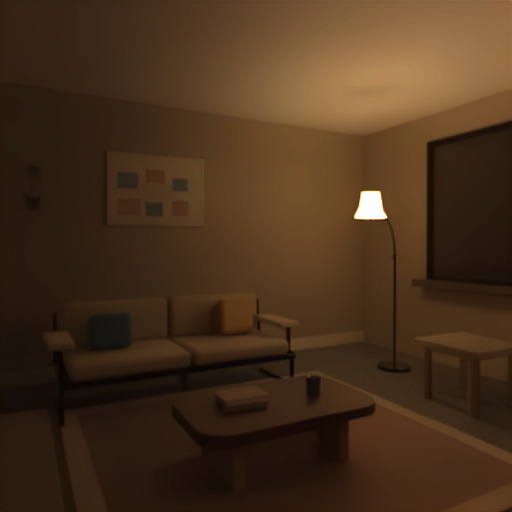}} & \parbox[c]{\dimexpr(\linewidth-1.2em-2pt-14\tabcolsep)*1/8\relax}{\includegraphics[width=\linewidth]{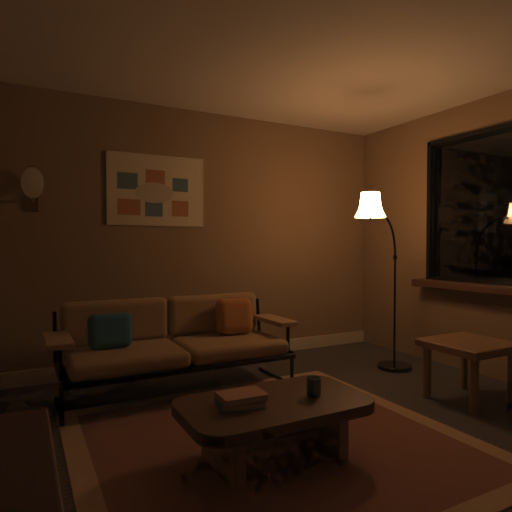}} \\
\end{tabular} \\
\addlinespace[2pt]
\midrule
\parbox[c]{1.2em}{\centering\rotatebox[origin=c]{90}{\scriptsize Out-of-frame target}} & \begin{tabular}[c]{@{}cccccccc@{}}
\parbox[c]{\dimexpr(\linewidth-1.2em-2pt-14\tabcolsep)*1/8\relax}{\includegraphics[width=\linewidth]{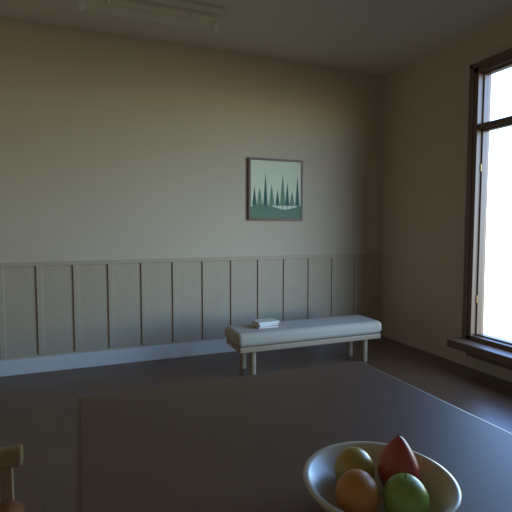}} & \parbox[c]{\dimexpr(\linewidth-1.2em-2pt-14\tabcolsep)*1/8\relax}{\includegraphics[width=\linewidth]{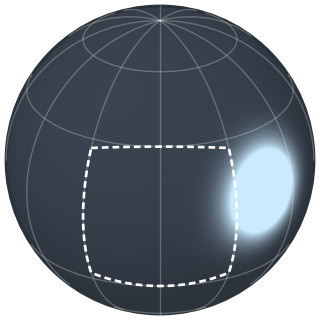}} & \parbox[c]{\dimexpr(\linewidth-1.2em-2pt-14\tabcolsep)*1/8\relax}{\includegraphics[width=\linewidth]{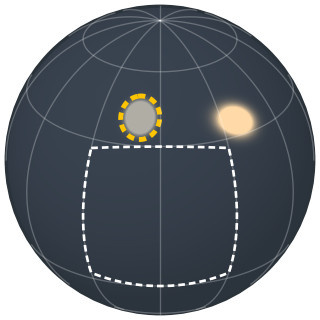}} & \parbox[c]{\dimexpr(\linewidth-1.2em-2pt-14\tabcolsep)*1/8\relax}{\includegraphics[width=\linewidth]{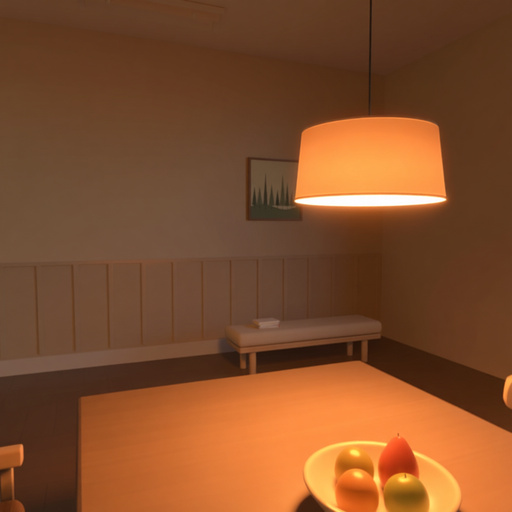}} & \parbox[c]{\dimexpr(\linewidth-1.2em-2pt-14\tabcolsep)*1/8\relax}{\includegraphics[width=\linewidth]{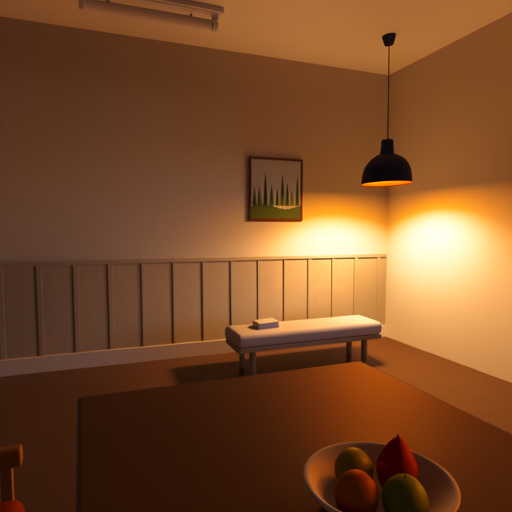}} & \parbox[c]{\dimexpr(\linewidth-1.2em-2pt-14\tabcolsep)*1/8\relax}{\includegraphics[width=\linewidth]{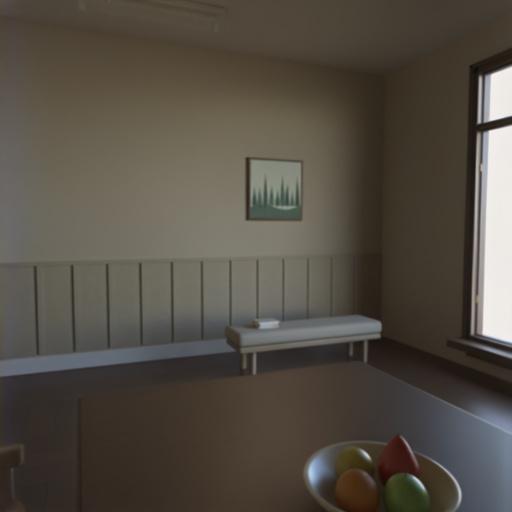}} & \parbox[c]{\dimexpr(\linewidth-1.2em-2pt-14\tabcolsep)*1/8\relax}{\includegraphics[width=\linewidth]{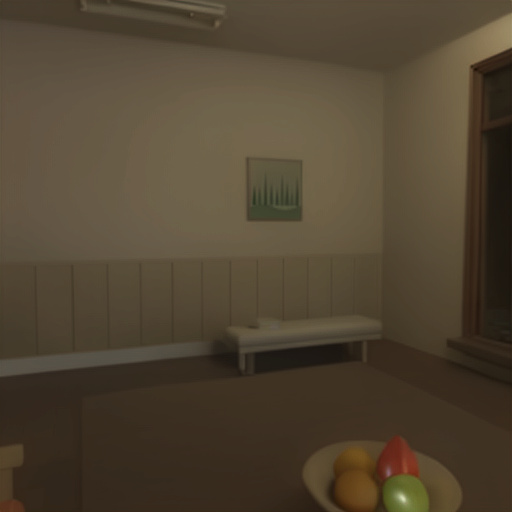}} & \parbox[c]{\dimexpr(\linewidth-1.2em-2pt-14\tabcolsep)*1/8\relax}{\includegraphics[width=\linewidth]{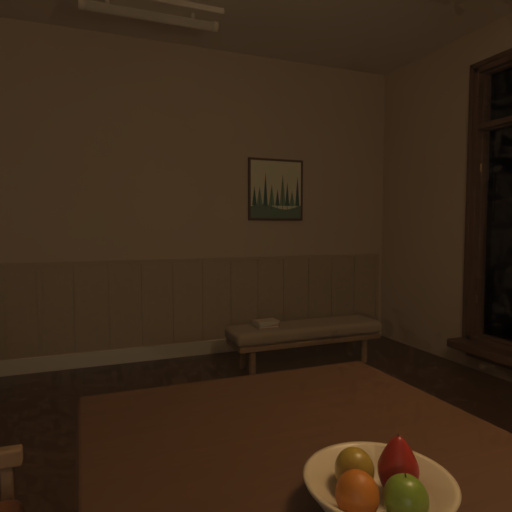}} \\
\addlinespace[3pt]
\parbox[c]{\dimexpr(\linewidth-1.2em-2pt-14\tabcolsep)*1/8\relax}{\includegraphics[width=\linewidth]{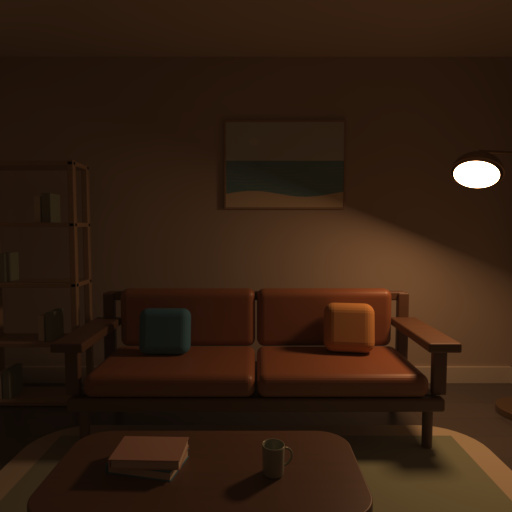}} & \parbox[c]{\dimexpr(\linewidth-1.2em-2pt-14\tabcolsep)*1/8\relax}{\includegraphics[width=\linewidth]{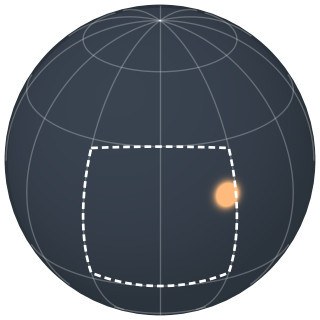}} & \parbox[c]{\dimexpr(\linewidth-1.2em-2pt-14\tabcolsep)*1/8\relax}{\includegraphics[width=\linewidth]{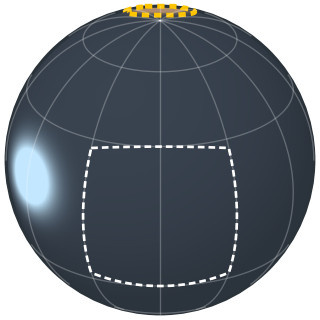}} & \parbox[c]{\dimexpr(\linewidth-1.2em-2pt-14\tabcolsep)*1/8\relax}{\includegraphics[width=\linewidth]{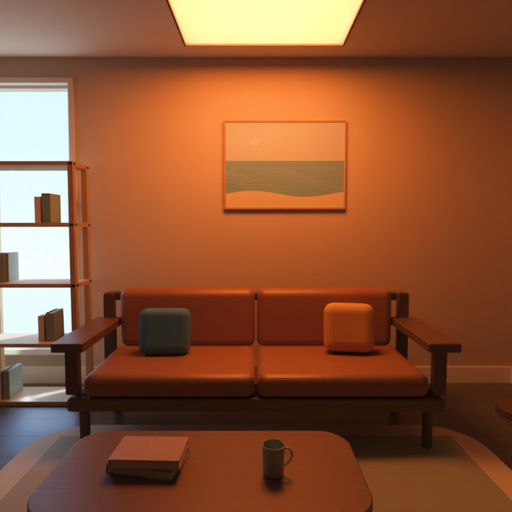}} & \parbox[c]{\dimexpr(\linewidth-1.2em-2pt-14\tabcolsep)*1/8\relax}{\includegraphics[width=\linewidth]{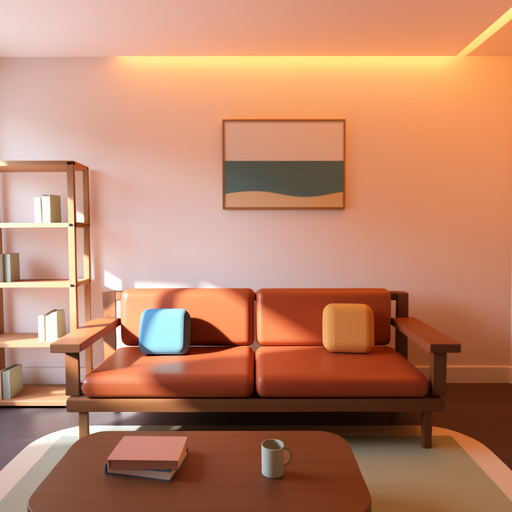}} & \parbox[c]{\dimexpr(\linewidth-1.2em-2pt-14\tabcolsep)*1/8\relax}{\includegraphics[width=\linewidth]{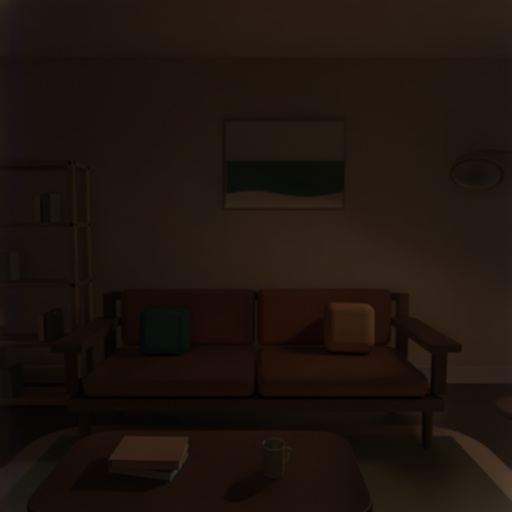}} & \parbox[c]{\dimexpr(\linewidth-1.2em-2pt-14\tabcolsep)*1/8\relax}{\includegraphics[width=\linewidth]{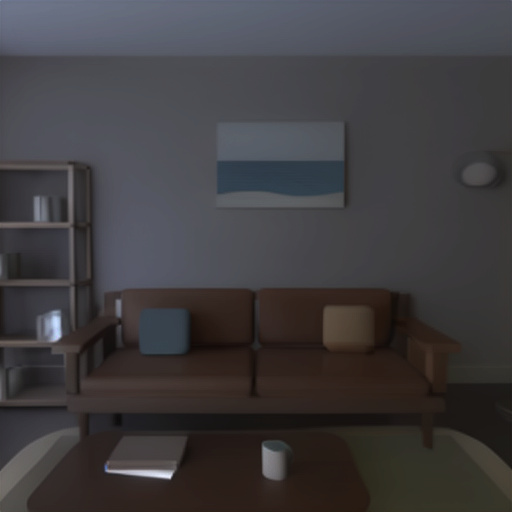}} & \parbox[c]{\dimexpr(\linewidth-1.2em-2pt-14\tabcolsep)*1/8\relax}{\includegraphics[width=\linewidth]{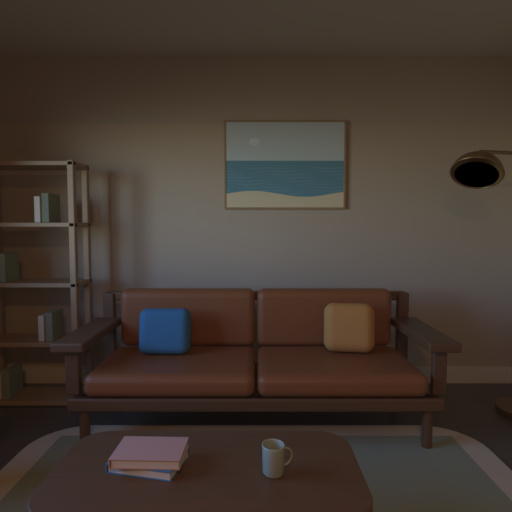}} \\
\addlinespace[3pt]
\parbox[c]{\dimexpr(\linewidth-1.2em-2pt-14\tabcolsep)*1/8\relax}{\includegraphics[width=\linewidth]{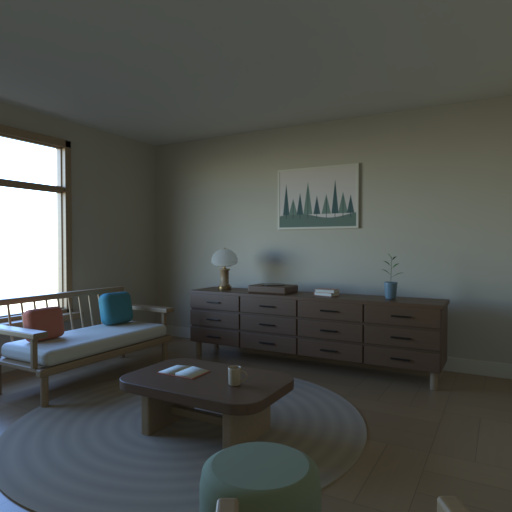}} & \parbox[c]{\dimexpr(\linewidth-1.2em-2pt-14\tabcolsep)*1/8\relax}{\includegraphics[width=\linewidth]{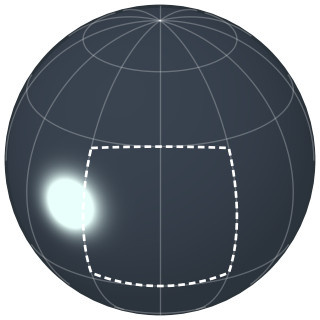}} & \parbox[c]{\dimexpr(\linewidth-1.2em-2pt-14\tabcolsep)*1/8\relax}{\includegraphics[width=\linewidth]{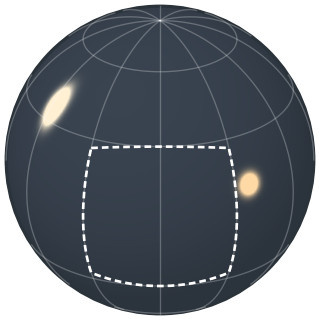}} & \parbox[c]{\dimexpr(\linewidth-1.2em-2pt-14\tabcolsep)*1/8\relax}{\includegraphics[width=\linewidth]{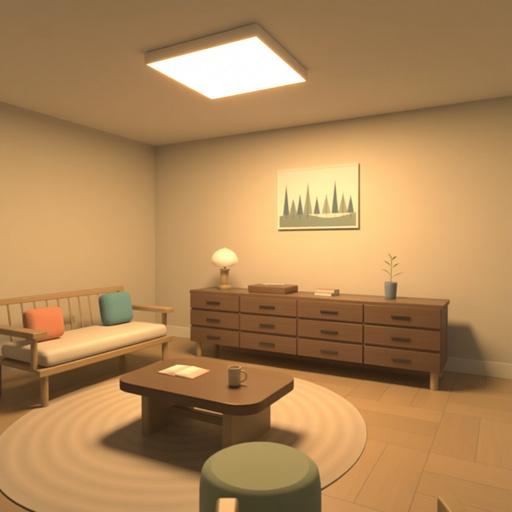}} & \parbox[c]{\dimexpr(\linewidth-1.2em-2pt-14\tabcolsep)*1/8\relax}{\includegraphics[width=\linewidth]{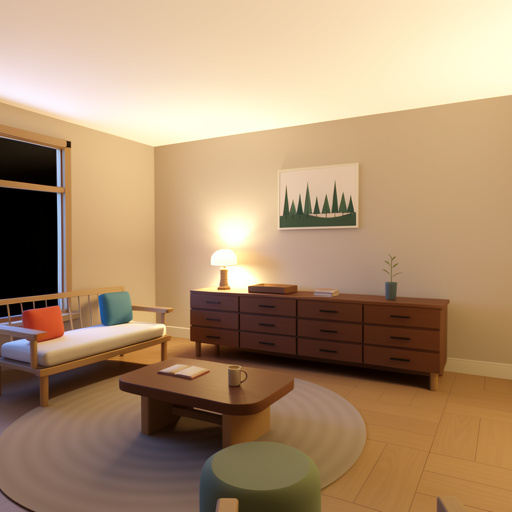}} & \parbox[c]{\dimexpr(\linewidth-1.2em-2pt-14\tabcolsep)*1/8\relax}{\includegraphics[width=\linewidth]{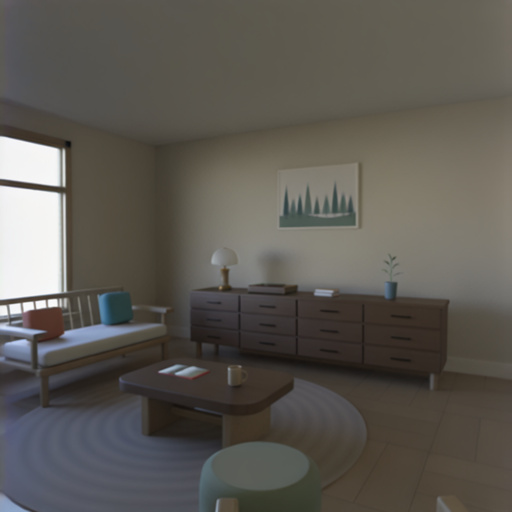}} & \parbox[c]{\dimexpr(\linewidth-1.2em-2pt-14\tabcolsep)*1/8\relax}{\includegraphics[width=\linewidth]{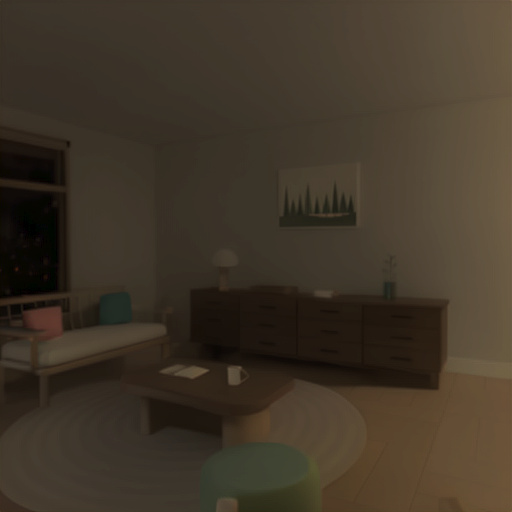}} & \parbox[c]{\dimexpr(\linewidth-1.2em-2pt-14\tabcolsep)*1/8\relax}{\includegraphics[width=\linewidth]{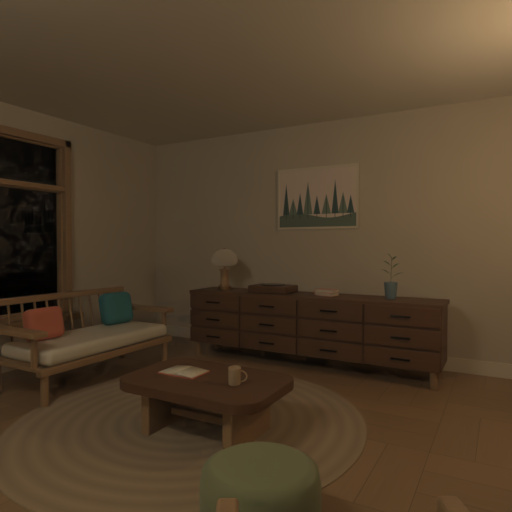}} \\
\end{tabular} \\
\addlinespace[2pt]
\end{tabular}
\endgroup
\caption{Qualitative relighting results for in-frame targets (top) and out-of-view targets (bottom). The input and target lighting are shown as ASGs projected on spheres. The input FOV is indicated by the white dashed lines, and the out-of-frame targets on the back of the scene are indicated by yellow dashed lines. Qwen-Image-Edit and FLUX.2 Klein are given textual descriptions of the desired lighting conditions. SyncLight is provided with another view of the same scene for out-of-view targets.}
\label{fig:relighting}
\end{figure*}

\subsection{HDR environment map generation}

We now evaluate our full pipeline, where the understanding model predicts ASGs from the input crop, and the generation model synthesizes the HDR environment map conditioned on the crop and the ASGs. We compare against StyleLight \cite{wang2022stylelight}, EverLight \cite{dastjerdi2023everlight}, LuxDiT \cite{liang2026luxdit}, DiffusionLight-Turbo \cite{Chinchuthakun2025DiffusionLightTurbo}, UniLight \cite{zhang2026unilight}, and LiMo \cite{bolduc2026limo}. All methods receive the same LDR crops, and all outputs are resized to $512\!\times\!1024$.

As shown in \cref{tab:lighting-metrics}, our \method achieves the best metrics in most cases, on both environment maps and renders, across all three datasets. The largest gain comes from the perceptual quality, where DreamSim$_\downarrow$ drops from 0.326 to 0.208 on Laval Indoor, from 0.286 to 0.201 on Poly Haven Outdoor. \Cref{fig:lighting-images} shows example qualitative results (see supplement for more), demonstrating that our method closely matches the ground truth both in terms of visual appearance (env. maps) and HDR lighting (9 spheres). 

\begin{table}[t]
\centering
\caption{Image relighting benchmark. In-frame: the target is lit only by lights visible in the camera view. Out-of-frame: the target is lit by lights outside the camera view. Best result is in bold, second best is underlined.}
\label{tab:relighting}
\small
\setlength{\tabcolsep}{3pt}
\resizebox{\ifdim\width>\linewidth\linewidth\else\width\fi}{!}{%
\begin{tabular}{@{}clcccc@{}}
\toprule
\textbf{Target} & \multicolumn{1}{c}{\textbf{Method}} & \textbf{PSNR}$_\uparrow$ & \textbf{SSIM}$_\uparrow$ & \textbf{LPIPS}$_\downarrow$ & \textbf{DreamSim}$_\downarrow$ \\
\midrule
\multirow{5}{*}{\rotatebox[origin=c]{90}{\footnotesize In-frame}} & ScribbleLight & 10.10 & 0.506 & 0.496 & 0.327 \\
 & FLUX.2 Klein 9B & 12.71 & 0.691 & \underline{0.266} & 0.162 \\
 & Qwen-Image-Edit-2511 & 13.74 & 0.721 & 0.299 & \underline{0.161} \\
 & SyncLight & \underline{16.20} & \underline{0.732} & 0.319 & 0.205 \\
\cmidrule{2-6}
 & \textbf{Ours} & \textbf{21.93} & \textbf{0.874} & \textbf{0.251} & \textbf{0.100} \\
\midrule
\multirow{4}{*}{\rotatebox[origin=c]{90}{\footnotesize Out-of-frame}} & FLUX.2 Klein 9B & 10.05 & 0.663 & 0.387 & \underline{0.221} \\
 & Qwen-Image-Edit-2511 & 11.26 & \underline{0.696} & 0.462 & 0.256 \\
 & SyncLight & \underline{14.53} & 0.585 & \underline{0.358} & 0.260 \\
\cmidrule{2-6}
 & \textbf{Ours} & \textbf{17.99} & \textbf{0.750} & \textbf{0.334} & \textbf{0.195} \\
\bottomrule
\end{tabular}%
}
\end{table}

\begin{table}[t]
\centering
\caption{Ablation study for our light understanding (top) and light generation (bottom) models. Overall, \method strikes a good balance across all metrics. Note how ASGs help better match the shape of light sources compared to isotropic SGs (``Shape IoU''), with a very slight impact on other metrics.} 
\label{tab:ablation}
\footnotesize
\setlength{\tabcolsep}{2.5pt}
\resizebox{\ifdim\width>\linewidth\linewidth\else\width\fi}{!}{%
\begin{tabular}{@{}lccccc}
\toprule
\multicolumn{1}{c}{\textbf{Variant}} & \textbf{Recall}@30$_\uparrow$ & \textbf{Dir.} (\textdegree)$_\downarrow$ & \textbf{Log-I}$_\downarrow$ & \textbf{Color} (\textdegree)$_\downarrow$ & \textbf{Shape IoU}$_\uparrow$ \\ 
\midrule
\multicolumn{6}{l}{\textit{Light understanding model (direct ASG)}} \\
Positional assignment & 0.387 & 35.289 & 1.711 & 11.170 & \underline{0.587} \\
Isotropic SG & \underline{0.465} & \textbf{24.760} & \textbf{1.654} & \textbf{10.335} & 0.482 \\ 
w/o SpheRoPE & \textbf{0.472} & 25.977 & 1.719 & 11.140 & \textbf{0.613} \\
\textbf{\method (ours)} & 0.462 & \underline{25.534} & \underline{1.707} & \underline{10.970} & \textbf{0.613} \\
\midrule
\multicolumn{6}{l}{\textit{Light generation model (ASG fitted to generated env. map)}} \\
w/o lobe guidance & \underline{0.572} & 34.463 & 3.365 & 13.937 & 0.489 \\
w/o render loss & 0.566 & \underline{31.862} & \underline{2.838} & \underline{12.344} & \underline{0.589} \\
\textbf{\method (ours)} & \textbf{0.577} & \textbf{30.883} & \textbf{2.467} & \textbf{11.851} & \textbf{0.617} \\
\bottomrule
\end{tabular}%
}
\end{table}

\subsection{Relighting}

We evaluate relighting on the synthetic benchmark described in \cref{paragraph:relighting benchmark}. The benchmark is divided into two kinds of targets: in-frame targets, where the scene is only lit by light sources visible in the input image, and out-of-frame targets, where the scene is lit only by light sources outside the field of view. Prior relighting methods~\cite{choi2025scribblelight, magar2025lightlab, liang2026luxremix} focus exclusively on in-frame targets, where the light sources to be edited are visible in the image. Hidden targets are considerably more challenging, since the light source is not observed, and its effect on the scene needs to be inferred solely from the visible contents.

Against ScribbleLight \cite{choi2025scribblelight}, we compare on in-frame targets only. SyncLight \cite{serranolozano2026synclight} can handle out-of-frame targets by propagating an edit from an auxiliary view in which they are visible (this second view thus provides more information about the scene). We further compare against Qwen-Image-Edit~\cite{wu2025qwenimagetechnicalreport} and FLUX 2 Klein 9B~\cite{flux-2-2025} which offer only coarse lighting control through text; we construct prompts from the light position, color and intensity (see supplement). We could not include LightLab \cite{magar2025lightlab}, LuxRemix \cite{liang2026luxremix}, or TokenLight \cite{chaturvedi2026tokenlight} as they are not open-source. 

Quantitative results are shown in \cref{tab:relighting}. Overall, our proposed \method significantly outperforms all other baselines across all metrics. This is confirmed visually in \cref{fig:relighting} which shows that our method closely matches the ground truth. We find SyncLight often has trouble selecting the desired light source (\eg, 2nd row in \cref{fig:relighting}). In contrast, \method achieves a higher precision, even when target light sources are out of frame (\cref{tab:relighting,fig:relighting}, bottom). 

\subsection{Ablation}

We ablate design choices of both our light understanding and generation models in \cref{tab:ablation}.

For our understanding model, replacing Hungarian matching with positional assignment, where queries are supervised by lights sorted by decreasing intensity, lowers recall and raises the direction error by 10\textdegree{}, as the fixed ordering forces queries to solve an ambiguous ranking problem. While keeping only isotropic SGs slightly improves some metrics, the light shape matching (``Shape IoU'') drops sharply. Removing the SpheRoPE encoding has little effect on performance, showing that the input-image FoV can be learned by the encoder from the data---we keep it for symmetry and to avoid ambiguity.

In our generation model, removing either the lobe guidance (\ie, generating the environment map without the ASG condition) or the rendering loss (cf. \cref{sec:generation-model}) clearly decreases performance. 

\section{Conclusion}

To unify light understanding, HDR environment map estimation, and image relighting, \method relies on two key ideas. First, we use a \emph{shared spherical space} to represent images of arbitrary FoV, including full environment maps. Second, our understanding model predicts the scene lighting as a set of \emph{editable parametric lights}, represented as anisotropic spherical Gaussians (ASGs), and our generation model synthesizes HDR appearance conditioned on these ASGs. Together, these two models outperform task-specific methods on both HDR environment map estimation and relighting, even when light sources are out-of-frame.

\myparagraph{Limitations.} Several limitations remain. First, our representation is not spatially varying: it describes the light arriving at the camera viewpoint, but not the 3D position of each source. Second, our real training data relies on ASG pseudo-ground truth obtained from SAM3 segmentations, which may occasionally miss small or unusual fixtures. Finally, \method changes lighting effects but neither moves nor creates fixtures. One could first inpaint a new fixture and then relight the scene with \method, though inpainting fixtures into environment maps is itself challenging. We believe that addressing these points, in particular lifting the representation to 3D, is a promising direction toward fully controllable scene lighting.

\myparagraph{Acknowledgments.}
This work was partially supported by NSERC grant RGPIN-2020-04799 and partially done during Zhang’s internship at Adobe Research, London. Computing resources were provided by Adobe and the Digital Research Alliance of Canada.

\small
\bibliographystyle{ieeenat_fullname}
\bibliography{main}

\end{document}